%% file: main.tex
\RequirePackage{fix-cm}
\documentclass{article}
\newif\ifarxiv \arxivtrue
\usepackage[T1]{fontenc}
\usepackage{microtype,graphicx,booktabs,array}
\usepackage{style/preprint}
\input{style/packages}

\input{style/common}
\title{\papertitle}
\author{Hyunsung Lee\textsuperscript{1,*}\quad Kwangpyo Yoo\textsuperscript{2}\\
\textsuperscript{1}Spellbrush\quad \textsuperscript{2}Robros\\
\texttt{hyunsungl@sizigistudios.com}\quad \texttt{kpyoo@robros.co.kr}}
\hypersetup{pdftitle={\papertitle},pdfauthor={Hyunsung Lee, Kwangpyo Yoo}}

\newcommand{\figx}{1cm}
\newcommand{\icmlclearpage}{}

\newcommand{\columnfigure}[1]{\begin{figure}[htbp]\centering#1\end{figure}}

\begin{document}
\maketitle
\begingroup\renewcommand{\thefootnote}{*}%
\footnotetext{Corresponding author.}\endgroup
\suppressfloats[t]
\input{content/abstract}
\input{content/body}

\begingroup\small

\input{main.bbl}
\endgroup
\paperappendix
\input{content/appendix}
\end{document}

%% file: style/packages.tex
\usepackage{amsmath,amssymb,mathtools,amsthm,tikz}
\ifdefined\XeTeXdefaultencoding\XeTeXdefaultencoding "bytes"\fi
\usepackage{algorithm,algorithmic}
\ifdefined\XeTeXdefaultencoding\XeTeXdefaultencoding "utf8"\fi
\ifarxiv
  \definecolor{deep}{HTML}{125C70}
  \usepackage[hyperfootnotes=false,colorlinks=true,allcolors=deep]{hyperref}
\else
  \usepackage[hyperfootnotes=false]{hyperref}
\fi

%% file: style/common.tex
\newcommand{\paperquestion}{How Often Can an Updated System Repeat Its Old Choice?}
\newcommand{\papersubtitle}{Exact Coupling from Samples Alone}
\newcommand{\papertitle}{\paperquestion{} \papersubtitle}
\usepackage[capitalize,noabbrev]{cleveref}
\newtheorem{theorem}{Theorem}
\newtheorem{lemma}{Lemma}
\newtheorem{proposition}{Proposition}

\newcommand{\E}{\mathbb E}
\newcommand{\Prb}{\mathbb P}
\newcommand{\N}{\mathbb N}

\newcommand{\TV}{\mathrm{TV}}

\newcommand{\Bin}{\mathrm{Bin}}

\newcommand{\ind}{\mathbf{1}}

\makeatletter
\newcommand{\captype}[1]{\def\@captype{#1}\captionsetup{hypcap=false}}
\makeatother

\ifarxiv
\AddToHook{cmd/appendix/after}{\thickmuskip=4mu plus 4mu\setlength{\emergencystretch}{3em}\hbadness=5000}
\AddToHook{cmd/bibitem/before}{\setlength{\rightskip}{0pt plus 13pt}}
\AddToHook{cmd/scshape/after}{\raggedright\hyphenpenalty=10000}
\AddToHook{env/minipage/after}{\par}
\fi

\makeatletter
\newcommand{\floatsfromtop}{\setlength{\@fptop}{0pt}\setlength{\@fpbot}{0pt plus 1fil}}
\makeatother
\newcommand{\paperappendix}{%
  \clearpage
  \floatsfromtop
  \appendix
  \ifarxiv\else\onecolumn\AddToHook{env/minipage/after}{\par}\fi
  \allowdisplaybreaks
  \renewcommand{\topfraction}{0.95}\renewcommand{\bottomfraction}{0.9}\renewcommand{\textfraction}{0.05}\renewcommand{\floatpagefraction}{0.85}
  \setcounter{topnumber}{5}\setcounter{bottomnumber}{3}\setcounter{totalnumber}{8}
}

%% file: content/abstract.tex
\begin{abstract}
Sampling obscures whether an update has changed a language model: the old and the new version can make different choices on the same input even when their distributions are nearly identical.
After Qwen3-8B is quantized from BF16 to FP8, for example, the two versions recommend different products on 33\% of shopping queries, and at least 77\% of these differences are due to chance alone.
When people compare the two versions, every query with different choices needs a judgment, whatever the cause.
Sampling the new version until it repeats the old choice would avoid judgments but bias the comparison.
We ask how often the two choices can agree if the new one must still be distributed like a single sample from the new version.
We determine the highest agreement that any such algorithm can reach with at most $H$ independent samples per version.
Our lazy cyclic matcher (LCM) reaches it with fewer samples than matching two full batches, because it stops as soon as the old choice has its match.
On shopping queries with human relevance labels, LCM needs 44 to 84\% fewer judgments than common random numbers to detect the same change, and a comparison that the new version loses is 1.3 to 2.0 times as likely to be a true regression.
Where a choice leads to an expensive program run instead of a judgment, LCM cuts the time per request by about half compared with independent sampling.
\end{abstract}

%% file: content/body.tex
\section{Introduction}
\begin{figure}[t]
\centering
\input{figures/chance.tex}
\caption{\textbf{After a small update, most differences that people judge are chance differences, and LCM removes nearly all of them.} Share of 1,000 shopping queries on which the two recommendations differ, so that a person has to judge. Top row: the old version, Qwen3-8B in BF16, is asked twice. Below, it is compared with a new version in which the named part has changed. Left: independent samples. Right: our method, LCM, with at most 256 samples per version. The dark part is an upper bound on the total variation distance, the share of queries on which the update itself causes a difference. The light part is the share with a chance difference.}
\label{fig:chance}
\end{figure}
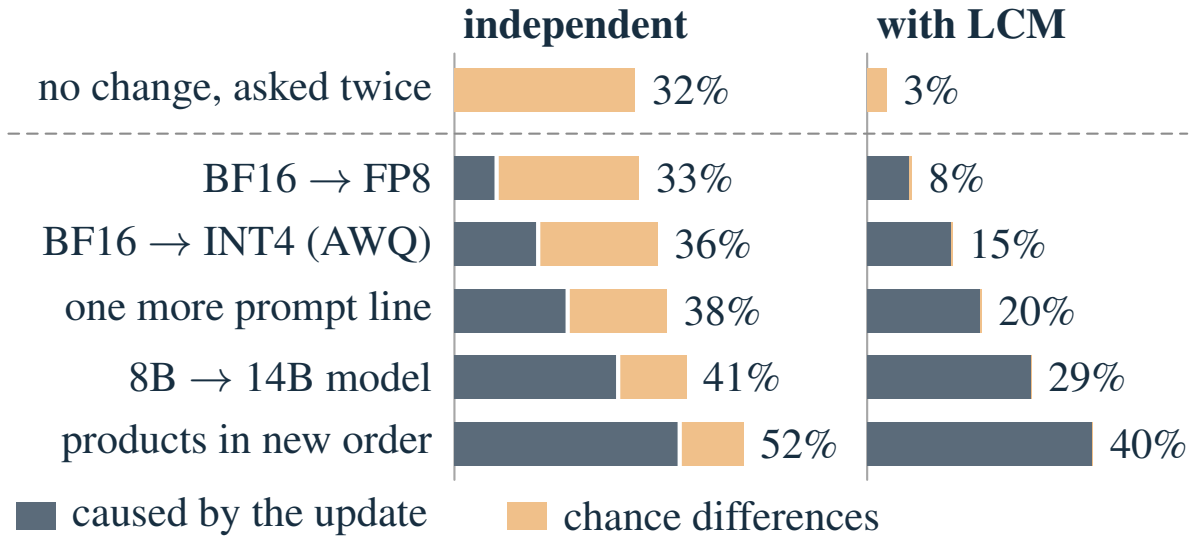

Consider a shop whose language model reads a customer's query, reasons about it and recommends one of 12 products. To run the model on less hardware, the shop wants to quantize it from BF16 to FP8. The new version may be just as good, or it may recommend worse products on some queries, and the shop wants to know this before its customers do. It therefore runs both versions on the same queries and shows people the two recommendations side by side. Google ran 124,942 such experiments for changes to its search in 2023 \citep{google2023testing}. The human preferences tell whether the new version can replace the old one. Developers then open the comparisons that the new version lost and read its recommendations, to find out what went wrong \citep{kahng2024comparator}. The test therefore needs an actual recommendation of the new version for every query. If both versions recommend the same product, there is nothing to judge, and tests of web search skip such queries \citep{li2023pretrained}. If the recommendations differ, a person has to decide, for which a crowd worker earns about \$.37 \citep{gienapp2025crowd}.

The shop thus pays for every difference and learns about the update from the differences alone. But a difference need not come from the update, because language models sample their answers. For the query ``pastel throw pillows'', the old version recommends one pillow 79\% of the time and another one 20\% of the time. After quantization, it is 79 and 18\%. The update has changed almost nothing, yet if each version is asked once, the two recommendations differ 34\% of the time.

Over 1,000 queries, the old and the new version differ on 33\%. This is hardly more than the old version differs from itself: asked the same query twice, it recommends two different products on 32\% (\cref{fig:chance}, top left). The share of queries on which the update itself causes a difference is the \emph{total variation distance} between the two versions. All other differences are \emph{chance differences}, here at least 77\%. People are paid to judge chance differences all the same, and developers search them for errors that the update did not cause. Chance differences also make it harder to measure whether the new version is better \citep{milanifard2016launch}. Quantization can change many answers even when the accuracy hardly changes \citep{dutta2024accuracy}, and larger updates, such as one more line in the prompt or a 14B instead of an 8B model, increase the total variation distance (dark bars in \cref{fig:chance}). But chance differences occur after every update (light bars).

An obvious remedy is to give both versions the same random seed, known as \emph{common random numbers} (CRN), but in our test this removes almost no chance differences. Off-policy evaluation reweights past results and gives the average change without any new recommendation (Section~\ref{sec:when}). But an average can improve although the new version fails on queries that the old one answered well \citep{yan2021positive}, and then developers have nothing to look at. A cache has a new recommendation only when a query returns. We therefore have to sample one for every query, as a customer would get it.

But the two costs of the test are far apart. Even if a judgment cost only \$.11, it would still cost as much as about 500 samples (Section~\ref{sec:when}). This leaves us some freedom. The recommendation $X$ of the old version is on file, but we can sample the new version several times before we choose its recommendation $Y$. Whenever $Y$ equals $X$, no judgment is needed.

The simplest way, \emph{sampling until a match}, draws from the new version until $X$ appears, but this biases the comparison. Suppose that the old version recommends the first of two products half of the time and the new version 10\% of the time. With up to 16 such samples, the new version seems to recommend this product 41\% of the time, because $Y$ now mostly repeats the old version. In the tests of Section~\ref{sec:timed} sampling until a match reports a gain after almost every update, even when the new version is worse. We therefore require that $Y$ is distributed like a single sample from the new version, and call such an algorithm \emph{exact}. Our question is:
\begin{quote}
\emph{How often can an exact algorithm make $Y$ equal $X$?}
\end{quote}
With known probabilities, a maximal coupling gives the answer. Here they are unknown, because the probability of a product is a sum over all texts that the model could have written before naming it. We can only draw samples.

\paragraph{Contributions.}
\textbf{When samples are cheap and evaluations are expensive, we draw more samples to avoid chance differences, and so compare two versions with fewer evaluations.} Our \emph{lazy cyclic matcher} (LCM) samples both versions in pairs and matches equal samples. It stops as soon as $X$ has its match and returns it as $Y$. If $X$ stays without a match, it returns an unmatched sample of the new version. Since samples of both versions are matched, $Y$ remains distributed like a single sample from the new version, and the comparison is not biased.
\begin{itemize}
\setlength{\itemsep}{2pt}\setlength{\parskip}{0pt}
\item \textbf{An upper bound on the agreement.} With at most $H$ independent samples per version, no exact algorithm makes $Y$ equal $X$ more often than \emph{full-batch matching}, a known method that draws all $H$ samples from each version and pairs equal ones (\cref{thm:cap}).
\item \textbf{An algorithm that attains it with fewer samples.} LCM stops as soon as it finds the match of $X$ (Section~\ref{sec:partner}). For similar versions, no exact algorithm that samples in pairs attains the bound with noticeably fewer samples (\cref{thm:draws}).
\item \textbf{Fewer judgments and less computing time.} On 1,000 shopping queries with human labels, LCM needs 44 to 84\% fewer judgments than common random numbers to detect the same change (Section~\ref{sec:picks}). For programs, SQL queries and simulations, it cuts the time per request by about half compared with independent sampling (Section~\ref{sec:timed}).
\end{itemize}

\section{The sampling problem}\label{sec:setting}
We look at one input at a time, such as one query in the shop. A choice is a discrete random variable, and we call its possible values \emph{outcomes}, here the products. There are at least two outcomes and at most countably many. Let $P=(p_i)$ be the distribution of the old version's choice and $Q=(q_i)$ that of the new version's. We can draw independent samples $A_0,A_1,\ldots$ from $P$ and $B_0,B_1,\ldots$ from $Q$, and the stored choice is the first of them, $X=A_0$.

An algorithm looks at the samples drawn so far, decides from which version to sample next, possibly at random, and almost surely stops with an output $Y$. It is \emph{exact} if $Y\sim Q$ for every pair $P,Q$, where $X$ counts as random along with everything that the algorithm does. Asking for $Y\sim Q$ at each fixed value of $X$ would be too much, because $Y$ would then be independent of $X$ and could not favor it. An algorithm has \emph{sample budget} $H$ if it never takes more than $H$ samples from either version, with $X$ included.

If the probabilities were known, a maximal coupling would make the two choices agree on outcome $i$ with probability $\min(p_i,q_i)$ \citep{lindvall1992lectures}. They would still differ with probability $d=\TV(P,Q)=\tfrac12\sum_i|p_i-q_i|$, the total variation distance, and no coupling does better. We call $\Prb(X\ne Y)$ the \emph{mismatch probability} of an algorithm. Its excess over this optimum, the probability of a chance difference, is the \emph{suboptimality gap}
\begin{equation}\label{eq:loss}
\begin{aligned}
\Delta&=\Prb(X\ne Y)-d\\
 &=\sum_i\big[\min(p_i,q_i)-\Prb(X=Y=i)\big].
\end{aligned}
\end{equation}
The \emph{agreement} $\Prb(X=Y)$ is $1-d-\Delta$, and $1-d$ is its maximum over all couplings.

\paragraph{Evaluations and samples.}
If $Y\ne X$, the input needs an \emph{evaluation}. In the shop, a person judges the two products. In Section~\ref{sec:timed}, where a choice is a program or a query plan, $Y$ is run and its result is compared with the stored result of $X$. If $Y=X$, the evaluation is skipped, so the outcome has to contain everything that determines the result. Since an algorithm spends samples to avoid evaluations, we state the \emph{evaluation cost} $r$ in samples.

\section{How often can two versions agree?}\label{sec:cap}
Draw $t$ samples from each version and match equal ones as far as possible. The share of unmatched samples is the total variation distance between the two empirical distributions $\widehat P_t$ and $\widehat Q_t$. Put
\[
 \mu_t=\E\,\TV(\widehat P_t,\widehat Q_t),\qquad
 \Delta_t^*=\mu_t-d.
\]
\emph{Full-batch matching} draws $H$ samples from each version, with $X$ among those of the old one. It shuffles the first batch and remembers where $X$ went. It then matches as many equal samples as possible, pairs the remaining ones in any way, looking only at the outcomes and not at the position of $X$, and returns the sample paired with $X$. Since $X$ is equally likely to be at any position, this sample is uniform in the second batch and therefore follows $Q$. Full-batch matching is thus exact, and its mismatch probability is $\mu_H$. It is balanced minibatch optimal transport with Hamming cost \citep{fatras2020wasserstein,fatras2021minibatch,boite2026expected}. Hiding a given sample at a random position of a batch and returning the sample matched to it is also known from mechanism design \citep{hartline2015bayesian,dughmi2021bernoulli}. What is new is that no exact algorithm does better, even if it decides after every sample where to sample next and when to stop.

\begin{theorem}[Fixed sample budget]\label{thm:cap}
Every exact algorithm with sample budget $H$ has mismatch probability at least $\mu_H$, and one algorithm attains equality for every pair $P,Q$. The smallest possible suboptimality gap is thus $\Delta_H^*$.
\end{theorem}

\begin{proof}
When the algorithm has stopped, continue sampling until both batches have $H$ samples. Given the count vectors $N,M$ of the two batches, all orders of the samples are equally likely, whatever $P$ and $Q$ are. The algorithm therefore returns $i$ with a conditional probability $f_i(N,M)$ that does not depend on $P,Q$. Since the algorithm is exact, $f_i$ has mean $q_i$, and so does $M_i/H$.

The functions $f_i(N,M)$ and $M_i/H$ of the counts must coincide. With finitely many outcomes, the mean of their difference is a polynomial in the probabilities, homogeneous of degree $H$ in each of the two vectors. This polynomial vanishes for all pairs of probability vectors and hence, by scaling, for all positive vectors. Each pair of counts contributes its own monomial, so every coefficient is zero. Since a pair of counts involves finitely many outcomes, this extends to countably many.

Given the counts, $Y$ thus has distribution $M/H$, and $X$ has distribution $N/H$ because all orders are equally likely. Two variables with these distributions satisfy
\[
 \Prb(X\ne Y\mid N,M)\ \ge\ \TV(N/H,M/H).
\]
Averaging gives the bound, which full-batch matching attains.
\end{proof}

\paragraph{The role of adaptive sampling.}
Why can an algorithm not do better by sampling more where it matters? Because it has to be exact for every pair $P,Q$. Once the counts of both batches are fixed, $Y$ has to be distributed as a uniform sample from the second batch, just as $X$ is a uniform sample from the first, and two such samples agree at most as often as the batches overlap. Adaptive sampling can still save samples, and this is what the next section uses.

\section{Finding one match lazily}\label{sec:partner}
Full-batch matching looks for a match of every sample of the old version, although only $X$ needs one. The lazy cyclic matcher (LCM) uses a matching that can be read position by position, starting at $X$, and stops when $X$ is matched.

Place $h$ pairs $(A_t,B_t)$ at the positions $0,\ldots,h-1$ of a circle, with $A_0=X$, and go around it clockwise. Every sample in $A$ waits for an equal sample in $B$, and a sample in $B$ is matched to the one that has waited for the shortest time, just as a closing parenthesis belongs to the last open one. To find the match of $X$ it is thus enough to count. Let $W$ be the number of samples equal to $X$ seen in $A$ minus those in $B$. This is a random walk, and the match of $X$ is the sample in $B$ where $W$ first returns to zero.

\columnfigure{%
\input{figures/ring_example.tex}
\caption{\textbf{LCM stops at the match of $X$ and skips the remaining samples.} Here $X=1$, and lines join matched samples. LCM reads five pairs, until the random walk $W$ returns to zero, and skips three.}
\label{fig:ring}
}

In the example of \cref{fig:ring}, $X=1$ and $W$ starts at 1. It stays there at position 1. At position 2 the old version repeats the outcome, and $W$ rises to 2. The 1 in $B$ at position 3 matches this later one, and $W$ is back to 1. The next 1, at position 4, lowers $W$ to zero and is the match of $X$. LCM returns it, and the pairs at positions 5 to 7 are never drawn.

\paragraph{When the search fails.}
If $W$ is still positive after all $h$ positions, $X$ is unmatched. It is then paired with one of the unmatched samples in $B$, chosen uniformly so that the algorithm stays exact. LCM tries random positions $s$ until $B_s$ is unmatched. To check a position, it looks for the match of $B_s$ in $A$. This is the search of \cref{fig:ring} run backward from $s$, with the roles of $A$ and $B$ exchanged. If it finds a match, LCM rejects the position. If it finds none, $B_s$ becomes the output. No new pairs are drawn for this.

\begin{algorithm}[H]
\caption{Lazy cyclic matcher, LCM$(h)$}\label{alg:ring}
\begin{algorithmic}[1]
\STATE Draw each pair when it is first read, and keep it.
\STATE Search forward from position 0 for the match of $X$.
\IF{$W$ returns to zero}
\STATE \textbf{return} $X$.
\ENDIF
\REPEAT
\STATE Choose a uniform position $s$ with replacement.
\STATE Search backward from $s$ for the match of $B_s$.
\UNTIL{the walk stays positive for $h$ positions}
\STATE \textbf{return} $B_s$.
\end{algorithmic}
\end{algorithm}

The output is exact because the construction treats all positions alike. It pairs every position of $A$ with one of $B$, by first returns \citep{holroyd2005extra} where equal samples are available and uniformly at random among the unmatched ones. Since rotating the circle changes nothing, $X$ could as well sit at a uniformly random position. The sample paired with it is then uniform in $B$ and follows $Q$.

\paragraph{Expected sample size.}
After $t$ positions, $X$ is unmatched as often as in full-batch matching with $t$ samples per version.

\begin{lemma}[Survival]\label{lem:survival}
After the first $t\le h$ positions, LCM$(h)$ has not found a match with probability $\mu_t$. It takes an expected number of
\begin{equation}\label{eq:lcm_cost}
 c_h=1+\sum_{t=1}^{h-1}\mu_t\ \ge\ 1+(h-1)d
\end{equation}
samples per version and has suboptimality gap $\Delta_h^*$.
\end{lemma}

To see why, note that only the first $t$ positions matter for whether $X$ is matched by then. We may therefore close them into a smaller circle. If an outcome occurs $a$ times in $A$ and $b$ times in $B$ on this circle, the cycle lemma \citep{dvoretzky1947problem,takacs1962generalization} says that the search fails from exactly $(a-b)_+$ of its samples in $A$. Summing over the outcomes and dividing by $t$ gives the total variation distance between the two empirical distributions. Since $X$ could sit at any position, the mean $\mu_t$ of this distance is the probability that $X$ is still unmatched after $t$ positions. LCM reads position $t<h$ exactly in this case, and adding up these probabilities gives \eqref{eq:lcm_cost}. At $t=h$ the unmatched samples on the two sides have different outcomes, so the completion adds no match and the gap is $\mu_h-d$.

\begin{proposition}[Equal distributions]\label{prop:equal}
Let $P=Q$ and $S=\sum_i\sqrt{p_i(1-p_i)}$. If $0<S<\infty$, then
$\mu_h\sim S/\sqrt{\pi h}$ and $c_h\sim2S\sqrt{h/\pi}$.
\end{proposition}

LCM thus takes $2c_h\sim\tfrac4\pi S^2/\mu_h$ samples in total, and for large $h$ twice as many samples halve the gap. Could another algorithm do with fewer?

\begin{theorem}[Expected sample size]\label{thm:draws}
Let an exact algorithm with mismatch probability $\varepsilon$ take $n$ samples in expectation from the two versions together.
(i) Let $P$ and $Q$ have the same support and put $\delta=\min\{\max_i(p_i-q_i),\max_i(q_i-p_i)\}\le d$. If the algorithm always samples in pairs, has sample budget $H$ and attains $\mu_H$, then $n>2c_H/(1+\delta)-2$.
(ii) Let $P=Q$ and $0<S<\infty$. With or without a budget, $n\ge(1-o(1))\,S^2/\varepsilon$ as $\varepsilon\to0$. With two outcomes $n\ge S^2/\varepsilon$ for every $\varepsilon$, and every LCM$(h)$ has $n<\tfrac4\pi S^2/\mu_h$.
\end{theorem}

Part (i) is about algorithms that attain the bound of \cref{thm:cap} and, like LCM, sample in pairs. LCM takes $2c_H$ samples, so such an algorithm saves at most a share $\delta/(1+\delta)$ of them, plus two samples. This share is small after a small update, and also after one that moves probability between many outcomes, because $\delta$ is at most the largest change of a single probability. If the total variation distance between the versions is .1, for example, this share is at most about 9\%. If the update changes nothing, fewer than two samples can be saved.

Part (ii) drops the budget and asks only for the same mismatch probability when the two distributions are equal. Every exact algorithm then needs at least about $S^2/\varepsilon$ samples, and LCM with a large $h$ takes $4/\pi$ times this number. No algorithm can thus save more than $1-\pi/4$, or 21.5\%, of its samples. The reason is statistical. With two outcomes, $\ind\{Y=1\}-\ind\{X=1\}$ is an unbiased estimate of $Q(1)-P(1)$ with variance $\varepsilon$, and by the Cram\'er--Rao bound no unbiased estimate from $n$ samples has a variance below $S^2/n$ \citep{wolfowitz1947efficiency}. \citet{mendo2019asymptotically} uses this bound in the same way to show how many flips of one coin it takes to simulate another. Proofs are in Appendices~\ref{app:thm1} and~\ref{app:draws}.

\paragraph{Evaluations per request.}
Each mismatch costs one evaluation. By \cref{thm:cap}, no exact algorithm with sample budget $H$ therefore needs fewer evaluations for one request on average than LCM$(H)$. If the update changes nothing and the evaluation cost is high, LCM with its best budget also costs at most 13\% more in total than any exact algorithm (Appendix~\ref{app:draws}).

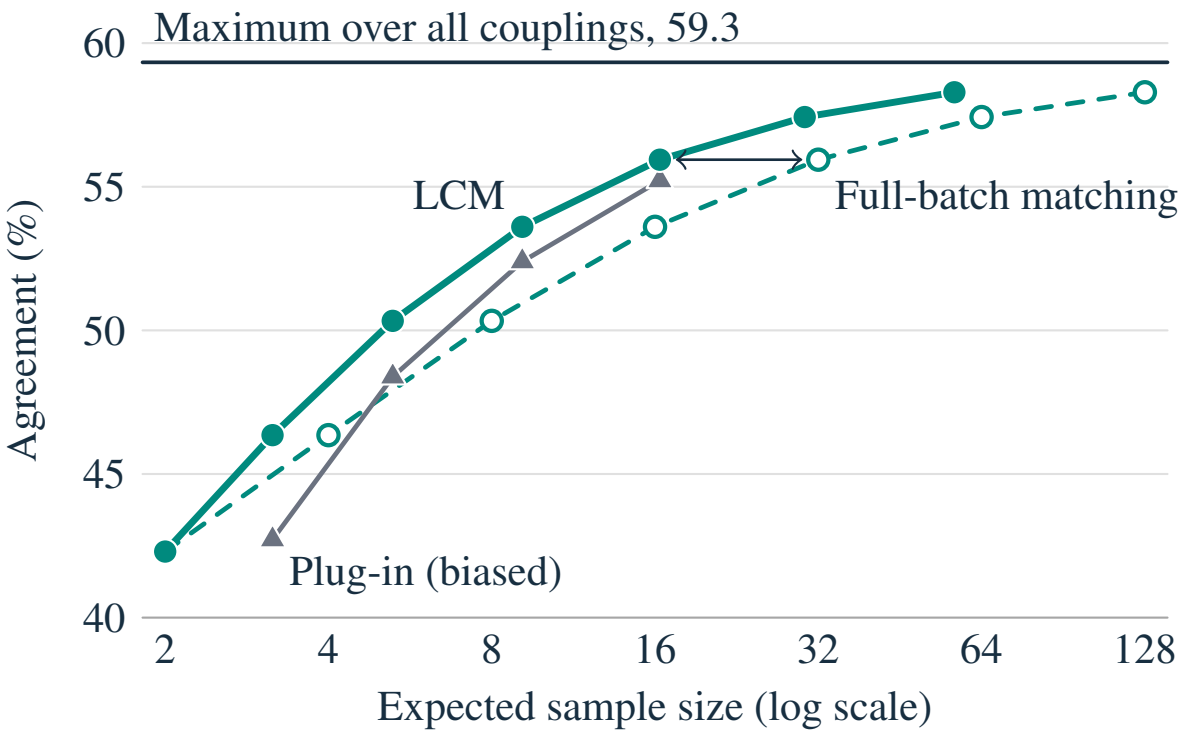
\begin{figure}[t]
\centering
\input{figures/agreement.tex}
\caption{\textbf{LCM agrees as often as full-batch matching and, from $h=16$ on, uses about half the samples.} Mean over 300 prompts. LCM and full-batch matching have one point per budget $h=1,2,4,\ldots,64$; the arrow joins the two at $h=16$. The plug-in coupling, for $h=2$ to 16, takes as many samples as LCM.}
\label{fig:agree}
\end{figure}

\paragraph{Stored answers.}\label{sec:finite}\label{sec:replay}
How many samples does early stopping save for real models? We take the answers of two language models, Qwen2.5-1.5B-Instruct and Llama-3.2-3B-Instruct \citep{qwen2024qwen25,meta2024llama32,borobia2026qvbon}, to 300 prompts from GSM8K and MATH-500 \citep{cobbe2021training,hendrycks2021measuring,lightman2024verify}. For each prompt we resample with replacement from 32 stored answers of each model, and the outcome is the normalized answer (Appendix~\ref{app:experiments}). \Cref{fig:agree} plots the agreement against the expected total number of samples, on a logarithmic axis. Independent samples agree 42.3\% of the time, and no coupling could exceed 59.3\%. With $h=16$, LCM and full-batch matching both reach 55.9\%, which is 80\% of the possible gain over independent sampling. Full-batch matching needs 32 samples for this, and LCM needs 16.3 on average, as the horizontal distance between the curves shows.

\paragraph{The plug-in coupling.}
A natural alternative, the \emph{plug-in coupling}, draws fresh samples from both versions, estimates the two distributions and applies a maximal coupling to the estimates. It is not exact: for $h\ge4$ its output deviates from $Q$ by about 1 pp in total variation. At the same expected sample size it also agrees less often than LCM at all four budgets (gray curve in \cref{fig:agree}; Appendix~\ref{app:plugin}).

\section{Comparing the choices of a language model}\label{sec:picks}
\begin{figure}[t]
\centering
\input{figures/picks.tex}\unskip
\caption{\textbf{LCM costs less than common random numbers after every update when it samples one by one, and most of the saving remains when it samples in rounds.} Total cost of detecting a change of 1 pp at \$.37 per judgment, relative to common random numbers at their best number of repetitions. Left: each product is charged once per query. Right: every judged pair is charged in full. 1,000 queries.}
\label{fig:picks}
\end{figure}
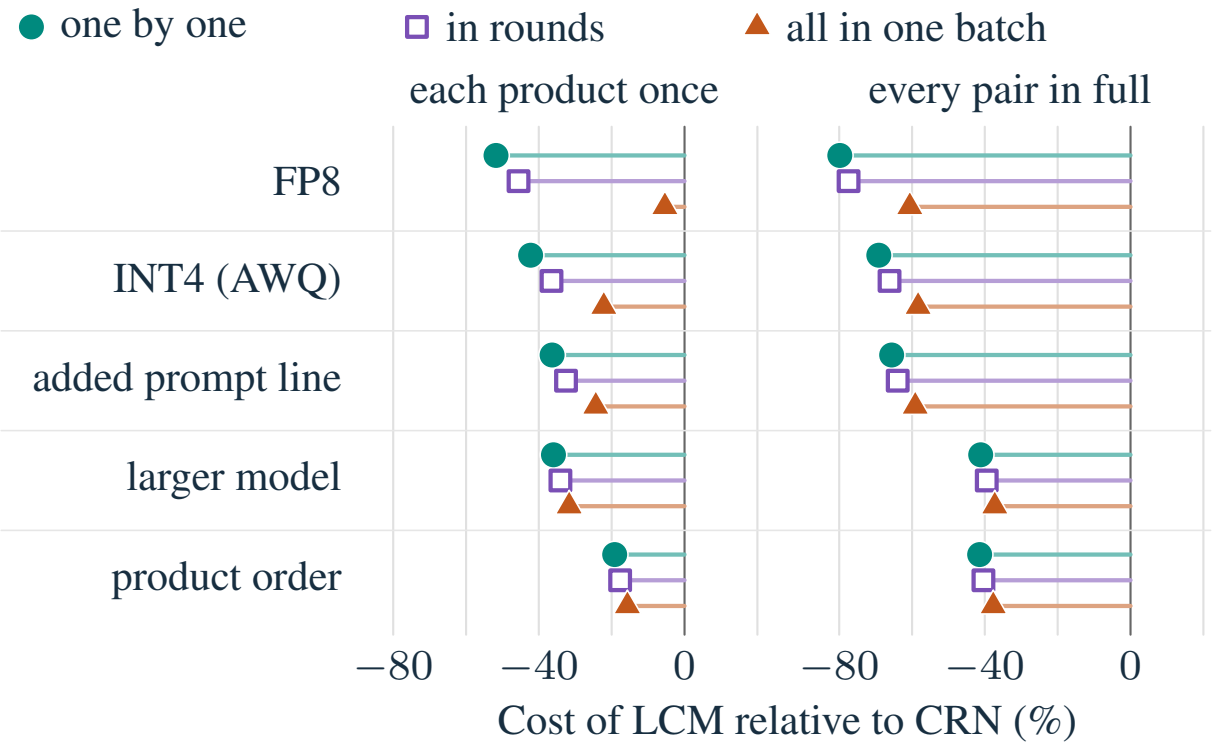

We now carry out the test of the introduction. Qwen3-8B \citep{yang2025qwen3} reads a query and 12 products of the Shopping Queries data \citep{reddy2022shopping}, reasons, and recommends one. We test the five updates of \cref{fig:chance}: quantization from BF16 to FP8 or, with AWQ, to INT4, one added line in the prompt, a larger model, Qwen3-14B, and a new product order. Every version answers each of 1,000 queries 1,024 times. People have labeled how well each product fits the query, and these labels give the preference for a pair: a version wins if only its product is labeled fully relevant.

\paragraph{Agreement.}
Our baseline, common random numbers, gives both versions the same seed for each query and skips equal choices. This is easy and exact, but it changes the agreement by at most .8 points from independent sampling (\cref{tab:picksagree}). The versions still differ on 33 to 51\% of the queries. On benchmarks where the models answer with a single letter, common random numbers save up to 75\% of the samples \citep{benz2026evaluation}. Here the models reason for about 2,000 tokens before they choose, and their texts can diverge early although they use the same random numbers. Under independent sampling, at least 77\% of the differences are chance differences after the smallest update and at least 22\% after the largest. LCM with $h=256$ leaves differences on 8 to 40\% of the queries (\cref{fig:chance}), and $h=512$ removes at most .4 points more.

\paragraph{What a test costs.}
We ask how much human work and GPU time a method needs to detect a change of 1 pp in the share of fully relevant products with a power of 80\%. The variance of its estimate determines the number of queries. A test may repeat a query with new samples, and a pair of products that was judged once is not judged again. A judgment costs \$.37, the pay of a crowd worker in a published study \citep{gienapp2025crowd}, and a sample costs its measured GPU time at \$5 per hour. The evaluation cost is then $r\approx1{,}700$ samples. The number of repetitions and the budget $h$ are those that cost least on 300 other queries.

We charge the human work in two ways. In the first, a person reads each product only once per query, even if it appears in several pairs, and each product costs half a judgment. This favors methods with many repetitions, such as common random numbers. The second charges every judged pair in full.

\paragraph{Results.}
After each of the five updates, LCM needs 44 to 84\% fewer judgments than common random numbers at their best number of repetitions. Common random numbers repeat the same queries many times to average out the chance differences, and the products then repeat as well. Even if each product is read only once, people read 23 to 59\% fewer products with LCM (\cref{tab:pickscount}).

\Cref{fig:picks} gives the cost, and marks left of zero mean that LCM costs less. If each product is charged once (left panel, circles), LCM costs 19 to 52\% less, and after every update the 95\% interval lies below zero (\cref{tab:picksprice}). It saves most after the smallest update, where most of the differences are chance differences. If every pair is charged in full (right panel), it costs 41 to 80\% less. At \$.11 to \$2.72 per judgment, LCM also costs less after every update (\cref{tab:prices}), and the two methods cost the same only at \$.06 per judgment or less.

\begin{table}[t]
\centering
\caption{\textbf{The saving of LCM grows with the cost of a judgment.} Cost of LCM relative to common random numbers at their best number of repetitions, in \%. A judgment costs \$.11 for 30 seconds of work, \$.37 for one crowd worker and \$2.72 for five. 1,000 queries.}\label{tab:prices}
\small\setlength{\tabcolsep}{3pt}\renewcommand{\arraystretch}{1.12}
\begin{tabular*}{\linewidth}{@{\extracolsep{\fill}}lrrrrrr@{}}
\toprule
 & \multicolumn{3}{c}{Each product once} & \multicolumn{3}{c}{Every pair in full}\\
\cmidrule(lr){2-4}\cmidrule(l){5-7}
Update & \$.11 & \$.37 & \$2.72 & \$.11 & \$.37 & \$2.72\\
\midrule
FP8 & $-$40 & $-$52 & $-$61 & $-$73 & $-$80 & $-$85\\
INT4 (AWQ) & $-$33 & $-$42 & $-$51 & $-$62 & $-$69 & $-$74\\
Added prompt line & $-$28 & $-$36 & $-$43 & $-$61 & $-$66 & $-$70\\
Larger model & $-$32 & $-$36 & $-$40 & $-$37 & $-$41 & $-$45\\
Product order & $-$13 & $-$19 & $-$27 & $-$37 & $-$41 & $-$46\\
\bottomrule
\end{tabular*}
\end{table}

\paragraph{An example.}
After the conversion to FP8, independent samples differ on an average of 330 of the 1,000 queries. At least 255 of these are chance differences, and the update itself causes at most 75. Common random numbers leave 326 differences and LCM with $h=256$ leaves 80. From these measurements we compute how large a new test has to be to detect a change of 1 pp. If every pair is charged in full, LCM uses 1,573 queries once, which leaves 125 pairs to judge and costs \$60. Common random numbers cost least with 128 repetitions on each of 179 queries, which leave 780 pairs and cost \$296. If each product is charged once, common random numbers cost least with 256 repetitions, namely \$117, compared with \$56 for LCM.

\paragraph{Finding regressions.}
A single lost comparison can itself be a chance difference. We therefore call a query a \emph{regression} only if its share of fully relevant products falls by at least 10 points. After the conversion to INT4, two thirds of the comparisons that the new version loses under LCM are regressions, compared with one third under common random numbers. Over the five updates this share is 1.3 to 2.0 times as high with LCM, and people judge 7 to 56\% fewer pairs for every regression that they find. Since fewer pairs are left to judge, one pass over the queries finds 16 to 35\% of the regressions, compared with 28 to 39\% under common random numbers (Appendix~\ref{app:picks}).

\paragraph{Sampling on a server.}
So far we have sampled one by one and charged only the samples that LCM reads. A server can instead sample in rounds of 16, 16, 32, 64 and so on, and stop after the round in which $X$ is matched. The output is the same, and 1.4 to 1.8 rounds per query are enough on average. LCM keeps most of its saving over common random numbers this way: 39 to 77\% of the cost if every pair is charged in full, and 18 to 46\% if each product is charged once (squares in \cref{fig:picks}). Drawing all $h$ pairs in one batch (triangles) gives up most of the advantage of stopping early. With FP8 and each product charged once, the saving then falls from 52 to 5\%, even with the best budget for this way of sampling, $h=64$.

\paragraph{Human preferences.}
In a second task the model chooses the best of four summaries of a post, and the preferences come from people who compared every pair \citep{stiennon2020learning}. We chose the settings on 300 posts and test on 600 others. The two versions agree on 64 to 75\% of the posts with common random numbers, about as often as with independent samples, and on 74 to 94\% with LCM$(256)$. LCM needs 45 to 75\% fewer judgments than common random numbers and costs 43 to 70\% less at \$.37 per pair. Both methods also give the new version nearly the same net win rate, its wins minus its losses, within .2 points (Appendix~\ref{app:picks}).

\section{Rerunning programs and queries}\label{sec:timed}\label{sec:workloads}
The release test of a query optimizer has the same structure, with reruns in place of judgments. Microsoft has rerun tens of thousands of jobs before each release of its SCOPE optimizer \citep{ammerlaan2021perfguard}, and such reruns can be the largest cost of the pipeline \citep{zhang2022deploying}. A job has to be rerun only if the new version chooses another plan, but a learned optimizer may choose at random. Bao, for example, trains its model on a bootstrap sample of past executions \citep{marcus2021bao}.

We time three systems of this kind. \textbf{GCC} chooses a loop tile for an integer kernel and compiles the code, \textbf{SQLite} chooses a join order and runs the query, and \textbf{Azure} chooses a server configuration for a window of the 2023 Azure traces of language model requests \citep{patel2024splitwise} and simulates it. Every policy is a randomized search fitted to past runs. On GCC the new policy tries one more random tile than the old one. On SQLite and Azure the updates add 50\% more past runs (\emph{retrain}), do this and also change the source of randomness (\emph{replace}), or add 10\% more runs (\emph{small}, on Azure alone). The evaluation cost is thousands of samples on GCC and SQLite and a few hundred on Azure (\cref{tab:formula}; Appendix~\ref{app:timedsetup}).

Each request brings a choice $X\sim P$ whose evaluation is already paid for, and asks for a choice $Y\sim Q$ and its result. The random numbers behind $X$ were not kept, so common random numbers cannot be used here (Section~\ref{sec:when} treats the case in which they can). The baseline is independent sampling, which reuses the result if $Y=X$.

\begin{figure}[t]
\centering
\input{figures/timing.tex}\unskip
\caption{\textbf{LCM saves about half of the time in these tests, and more than the plug-in coupling.} The left panel gives the time saved per request relative to independent sampling. The right panel gives the saving of LCM minus that of the plug-in coupling, either at the same expected sample size or with both budgets tuned. Bars are 95\% intervals. The tuned budgets of LCM are $h=108$ on SQLite and $h=16$ after the small update, and these are also shown on the left. Otherwise $h=16$ on GCC and 32 elsewhere.}
\label{fig:timing}
\end{figure}
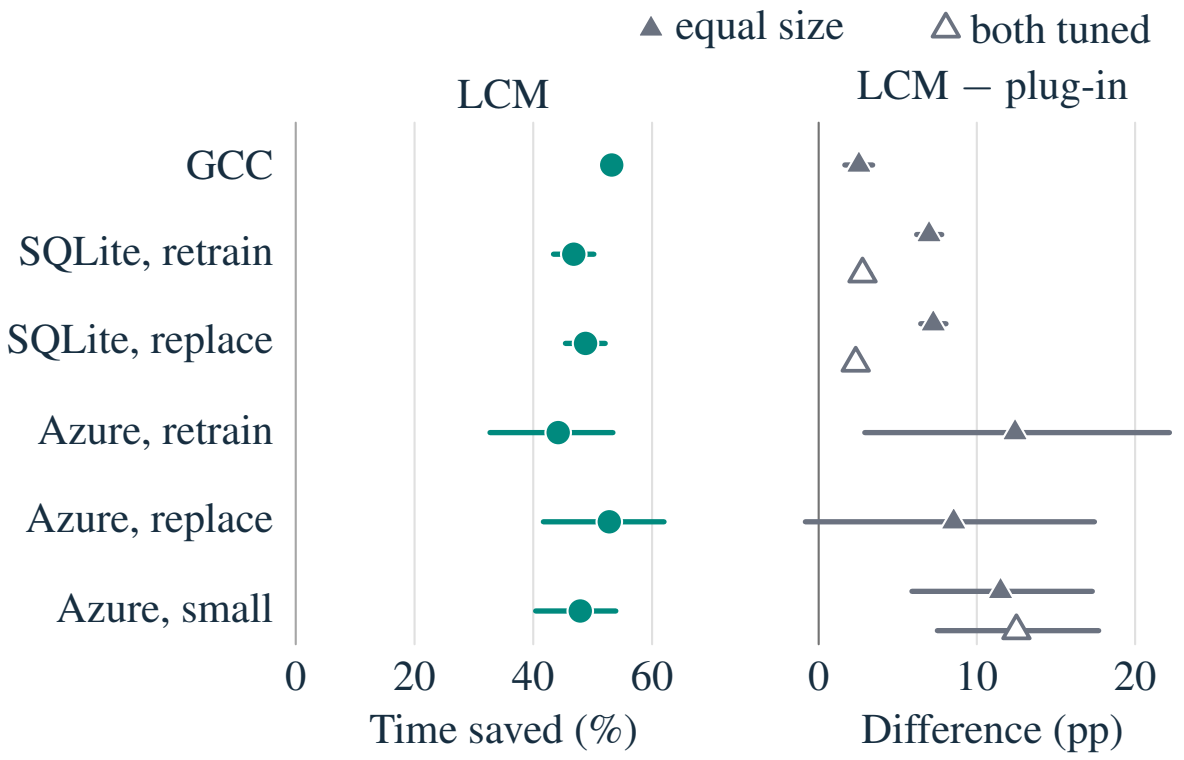

\paragraph{Time per request.}
LCM saves 44 to 53\% of the time for sampling, matching and evaluations in all six updates (\cref{fig:timing}, left), where the values for SQLite come from a replay with stored times. In the live test on SQLite it saves 56 and 62\% (\cref{tab:timed}). Under independent sampling, at least half of the reruns are due to chance differences (\cref{fig:chancetimed}), and LCM avoids most of these. After retraining on SQLite, for example, LCM needs 172 reruns per 1,000 queries, compared with 338 for independent sampling and at least 166 for any exact algorithm. In 30 further trainings on Azure, LCM saves 33\% after retraining and 42\% after the small update (\cref{tab:seeded}).

\paragraph{Comparison with the plug-in coupling.}
LCM also saves more time than the plug-in coupling, which is not exact (\cref{fig:timing}, right). At the same expected sample size (filled marks) the difference is 2.5 to 12.4 pp, and in the three updates for which we tuned both methods on separate data (open marks) it is 2.3 to 12.5 pp. The advantage comes from stopping early. On SQLite the two tuned methods agree almost equally often, but LCM needs 41 samples and the plug-in coupling 76 (\cref{tab:sqlreplay}). Stopping early saves less when many requests share the cost of a sample: where one set of sampled models serves a whole suite of queries, the tuned plug-in coupling saves 2.3 and 2.8 pp more on two of three PostgreSQL workloads (Appendix~\ref{app:timed}).

\paragraph{The effect of bias.}
Sampling until a match, the biased alternative of the introduction, can make a worse version look better. Repeating our updates with many trainings gives 191 pairs of an old and a new policy, and in 45 of these the new policy is measurably worse. With up to 4 or 16 samples, sampling until a match reports a gain in 189 of the 191 pairs and in 43 of the 45. After retraining on Azure, for example, there was no measurable gain on average, yet with up to four samples this method reports one of .54 pp $[.31,.76]$, as large as the real gain from replacement (\cref{tab:shortcut}). This apparent gain disappears when the new policy runs alone. The bias of the plug-in coupling is far smaller, about 1 pp in total variation or less at the budgets of \cref{fig:timing} (\cref{tab:timed,tab:timedsmall}), and it changes the mean result little (\cref{tab:timedbias}).

\section{When to use LCM}\label{sec:when}
LCM lowers the total cost when most inputs are new and an evaluation costs hundreds of samples. A typical case is the rollout of a new recommender system whose recommendations come from a language model. Most of its inputs are new, its probabilities are unknown, and a person has to judge every recommendation that changes. In general, four questions decide which method fits (\cref{tab:use}): the evaluation cost, whether inputs return, whether the random numbers of $X$ were kept, and whether only the average is wanted.

\begin{table}[t]
\centering
\caption{\textbf{The choice of method depends on the access to the two distributions and on the cost of an evaluation.} Every method except importance weighting returns $Y\sim Q$ exactly.}\label{tab:use}
\small\renewcommand{\arraystretch}{1.15}\setlength{\tabcolsep}{2pt}
\begin{tabular*}{\linewidth}{@{\extracolsep{\fill}}>{\raggedright\arraybackslash}p{.495\linewidth}>{\raggedright\arraybackslash}p{.485\linewidth}@{}}
\toprule
Situation & Method\\
\midrule
Only samples, mostly new inputs, expensive evaluations & LCM\\
Random numbers of $X$ on file & LCM with CRN\\
Probabilities are known & Maximal coupling\\
Inputs return, cheap evaluations & Cache, independent sampling\\
An evaluation costs a few samples & Independent sampling, CRN\\
Only the average is wanted & Importance weighting or LCM\\
\bottomrule
\end{tabular*}
\end{table}

\paragraph{Evaluation cost.}\label{sec:price}
Let independent samples agree with probability $a<1-d$. For $h\ge2$, LCM$(h)$ takes at least $2(1-a)$ additional samples and avoids at most $1-a-d$ evaluations. Its total cost can be lower only if
\begin{equation}\label{eq:pays}
 r>\frac{2(1-a)}{1-a-d}.
\end{equation}
On the stored answers of Section~\ref{sec:partner}, LCM$(2)$ costs less than independent sampling when $r$ exceeds 28.3, and LCM$(16)$ when it exceeds 105. At about 14 samples per evaluation, independent sampling was faster (\cref{tab:formula}). For a human judgment, the evaluation cost is far above these values: even at \$.11, $r$ is about 500. If a language model judges a pair for the cost of 2.6 samples, as in our test with summaries, common random numbers cost less by a factor of 1.1 to 1.7 (Appendix~\ref{app:picks}).

\paragraph{Inputs that return.}
On a new input $X$ is the only past choice, and LCM saves at least 33\% of the time on every system (\cref{tab:timedcache}). When inputs return and both methods keep every result, independent sampling finds more and more of its choices in the cache. LCM still takes less time on GCC and SQLite, where the evaluation cost is thousands of samples. On Azure, where it is lower, independent sampling takes no more time than LCM from request 7 for an input after retraining and from request 12 after replacement (\cref{fig:even}).

\paragraph{Common random numbers.}
If the random numbers that produced $X$ can be replayed, we can run $Q$ on them, which is also exact. When the result differs from $X$, LCM can continue the search with further pairs that share their random numbers. The output stays exact, and a larger budget never lowers the agreement (\cref{lem:seeds}). Which of the two is better alone depends on the update. Common random numbers save more time after the small update on Azure (\cref{tab:timedsmall}), and on GCC they agree 70.7\% of the time, compared with 58.9\% for LCM$(16)$. LCM saves more in the live test on SQLite (\cref{tab:seedpaired}). In a replay with new trainings, the combination saves more time than common random numbers alone after retraining, on both Azure and SQLite. On Azure it also saves more than LCM on independent samples, in both updates (\cref{tab:seeded}).

\paragraph{Importance weighting.}
If only the average change is wanted, we need no actual choice for each input and can weight each result by how often each version makes the choice. This also takes only samples. On SQLite, LCM takes .51 to .71 times as long as importance weighting to detect the same change. Weighting is faster by a factor of 1.3 after the small update on Azure, and by 1.2 on GCC at $h=16$. If the old results are stored, weighting needs almost no new runs on GCC and is 21 times faster (\cref{tab:weighting}).

The same is possible where people judge pairs. One can use full-batch matching, judge one of the unmatched pairs with a probability that grows with their share, and weight its judgment by the inverse of this probability. In the shopping task, this costs .99 to 1.23 times as much as LCM. If people have already judged the same inputs for an earlier update, one can also reuse their judgments and reweight them to the new version \citep{bhargava2024offpolicy}. This costs 34 to 55\% less than LCM in the shopping task, and 17 to 53\% less after four of five updates in the summary task (Appendices~\ref{app:picks} and~\ref{app:pays}).

\section{Related work}\label{sec:related}
\paragraph{Testing new versions.}
PerfGuard predicts which jobs will regress under a new optimizer and reruns only some of them \citep{ammerlaan2021perfguard}. We skip a rerun only when the choice is the same. \citet{balachandran2026pay} judges only the inputs on which two models with fixed predictions disagree, and proves that, for a given precision, the number of judgments needed grows about with the square of the share of these inputs. Training can lower this share by keeping the new model close to the old one \citep{milanifard2016launch}. We leave the new version as it is and avoid chance differences. Other methods lower the cost of estimating an average, by predicting the performance of a model from cached responses \citep{helm2026cached} or by sampling judgments with well-chosen probabilities \citep{schnabel2016unbiased,angelopoulos2025cost}. We instead reduce how many pairs there are to judge, and keep an exact sample from the new version for every input.

\paragraph{Couplings and the access they need.}
Maximal coupling needs the probabilities of both distributions \citep{lindvall1992lectures,thorisson2000coupling}. Later constructions couple many distributions at once \citep{angel2019pairwise} or use density ratios \citep{corenflos2022coupled}. In correlated sampling, each party knows its own distribution and both see the same random bits \citep{holenstein2007parallel,bavarian2020optimality}. Speculative decoding accepts a draft token with a probability computed from both models \citep{leviathan2023fast,chen2023accelerating}, and its extensions coordinate the sampling noise or couple lists of drafts \citep{daliri2024coupling,rowan2025list}. Closer to our goal, \citet{wen2026tree} and \citet{zhang2026scoring} share evaluations between policies or models through maximal couplings, for which they need the probability of each action or token sequence, and \citet{benz2026evaluation} compare models with common random numbers. We can only sample, and one of the samples is already fixed.

\paragraph{Minibatch optimal transport.}
Solving an assignment between two sampled batches gives a transport plan whose average has the correct marginals \citep{fatras2020wasserstein,fatras2021minibatch}. \citet{boite2026expected} study this expected plan, and \citet{haxholli2026minibatch} use minibatch transport in discrete flow matching. With a 0--1 cost, the plan already attains the bound in \cref{thm:cap}. We add the converse, which also covers algorithms that sample adaptively and stop early, and an algorithm that finds one match without the full assignment.

\paragraph{Exact simulation and estimation.}
Bernoulli factories and dice enterprises turn samples from unknown coins or dice into samples from a function of their probabilities \citep{keane1994bernoulli,nacu2005fast,morina2022bernoulli,taylor2026dice,leme2026combinatorial}, and coupled Markov chains remove bias from Monte Carlo estimates \citep{jacob2020unbiased}. TV can be estimated without a matched pair \citep{jiao2018minimax,price2026tv}. Here a sample from $Q$ already has the right distribution, and the difficulty is to match an earlier sample.

\section{Conclusion}
How often can the choices of two versions agree if the new one must still be distributed like a single sample from the new version? With at most $H$ independent samples per version, at most as often as in full-batch matching. LCM attains this bound and stops as soon as the old choice has its match. The same algorithm applies whether a person judges the new choice or a machine runs it. In the first case it needs 44 to 84\% fewer judgments than common random numbers, and in the second about half the time of independent sampling.

\paragraph{In practice.}
Keep the choices of the old version and, if possible, the random numbers that produced them. For each new input, sample both versions in rounds, let LCM return the choice of the new one, and evaluate it only if it differs from the old choice. A budget of $h=16$ or 32 is a good start at an evaluation cost of hundreds of samples. At thousands, larger budgets were better, $h=108$ on SQLite and $h=64$ to 512 for the language model.

\icmlclearpage
\section*{Impact Statement}\label{sec:impact}
LCM can lower the number of human judgments and reruns that a comparison of two versions needs. This can make it cheaper to test a system before it is released, and it can also mean less paid work for the people who judge. Two choices count as equal if they have the same outcome. If the outcome leaves something out, such as the reasoning behind a choice, a change that matters can go unseen, so it has to contain everything that is judged. Because the new choice can depend on the old one, error bars that treat the two as independent samples can be wrong.

\input{content/disclosure}

%% file: figures/chance.tex
\begin{tikzpicture}[x=\figx,y=1cm,font=\footnotesize,line join=round,line cap=round]
\definecolor{ink}{HTML}{172E40}\definecolor{upd}{HTML}{5B6B7A}\definecolor{luck}{HTML}{F0C08A}
\draw[black!35,line width=.4pt] (0.000,0)--(0.000,2.820);
\draw[black!35,line width=.4pt] (2.730,0)--(2.730,2.820);
\node[anchor=east,text=ink,inner sep=4pt] at (0,2.580) {no change, asked twice};
\fill[luck] (0.000,2.435) rectangle (1.196,2.725);
\node[anchor=west,text=ink,inner sep=3pt] at (1.196,2.580) {32\%};
\fill[luck] (2.730,2.435) rectangle (2.857,2.725);
\node[anchor=west,text=ink,inner sep=3pt] at (2.857,2.580) {3\%};
\draw[black!45,line width=.4pt,dash pattern=on 2pt off 1.5pt] ([xshift=-2.95cm]0,2.290)--([xshift=.6cm]4.247,2.290);
\node[anchor=east,text=ink,inner sep=4pt] at (0,2.000) {BF16 $\to$ FP8};
\fill[upd] (0.000,1.855) rectangle (0.279,2.145);
\fill[luck] (0.279,1.855) rectangle (1.221,2.145);
\draw[white,line width=.8pt] (0.279,1.845)--(0.279,2.155);
\node[anchor=west,text=ink,inner sep=3pt] at (1.221,2.000) {33\%};
\fill[upd] (2.730,1.855) rectangle (3.009,2.145);
\fill[luck] (3.009,1.855) rectangle (3.024,2.145);
\node[anchor=west,text=ink,inner sep=3pt] at (3.024,2.000) {8\%};
\node[anchor=east,text=ink,inner sep=4pt] at (0,1.560) {BF16 $\to$ INT4 (AWQ)};
\fill[upd] (0.000,1.415) rectangle (0.554,1.705);
\fill[luck] (0.554,1.415) rectangle (1.343,1.705);
\draw[white,line width=.8pt] (0.554,1.405)--(0.554,1.715);
\node[anchor=west,text=ink,inner sep=3pt] at (1.343,1.560) {36\%};
\fill[upd] (2.730,1.415) rectangle (3.284,1.705);
\fill[luck] (3.284,1.415) rectangle (3.292,1.705);
\node[anchor=west,text=ink,inner sep=3pt] at (3.292,1.560) {15\%};
\node[anchor=east,text=ink,inner sep=4pt] at (0,1.120) {one more prompt line};
\fill[upd] (0.000,0.975) rectangle (0.749,1.265);
\fill[luck] (0.749,0.975) rectangle (1.404,1.265);
\draw[white,line width=.8pt] (0.749,0.965)--(0.749,1.275);
\node[anchor=west,text=ink,inner sep=3pt] at (1.404,1.120) {38\%};
\fill[upd] (2.730,0.975) rectangle (3.479,1.265);
\fill[luck] (3.479,0.975) rectangle (3.486,1.265);
\node[anchor=west,text=ink,inner sep=3pt] at (3.486,1.120) {20\%};
\node[anchor=east,text=ink,inner sep=4pt] at (0,0.680) {8B $\to$ 14B model};
\fill[upd] (0.000,0.535) rectangle (1.083,0.825);
\fill[luck] (1.083,0.535) rectangle (1.533,0.825);
\draw[white,line width=.8pt] (1.083,0.525)--(1.083,0.835);
\node[anchor=west,text=ink,inner sep=3pt] at (1.533,0.680) {41\%};
\fill[upd] (2.730,0.535) rectangle (3.813,0.825);
\fill[luck] (3.813,0.535) rectangle (3.817,0.825);
\node[anchor=west,text=ink,inner sep=3pt] at (3.817,0.680) {29\%};
\node[anchor=east,text=ink,inner sep=4pt] at (0,0.240) {products in new order};
\fill[upd] (0.000,0.095) rectangle (1.490,0.385);
\fill[luck] (1.490,0.095) rectangle (1.913,0.385);
\draw[white,line width=.8pt] (1.490,0.085)--(1.490,0.395);
\node[anchor=west,text=ink,inner sep=3pt] at (1.913,0.240) {52\%};
\fill[upd] (2.730,0.095) rectangle (4.220,0.385);
\fill[luck] (4.220,0.095) rectangle (4.224,0.385);
\node[anchor=west,text=ink,inner sep=3pt] at (4.224,0.240) {40\%};
\node[anchor=base west,text=ink,inner sep=1.5pt] at (0,2.920) {\textbf{independent}};
\node[anchor=base west,text=ink,inner sep=1.5pt] at (2.730,2.920) {\textbf{with LCM}};
\fill[upd] ([xshift=-2.9cm]0,-0.330) rectangle ([xshift=-2.64cm]0,-0.150);\node[anchor=west,text=ink,inner sep=3pt] at ([xshift=-2.64cm]0,-0.240) {caused by the update};
\fill[luck] ([xshift=.35cm]0,-0.330) rectangle ([xshift=.61cm]0,-0.150);\node[anchor=west,text=ink,inner sep=3pt] at ([xshift=.61cm]0,-0.240) {chance differences};
\end{tikzpicture}

%% file: figures/ring_example.tex
\begin{tikzpicture}[x=.79cm,y=.545cm,font=\small,
 box/.style={draw=black!32,rounded corners=1pt,minimum width=.62cm,minimum height=.44cm,inner sep=1pt}]
\definecolor{walk}{HTML}{006E69}
\definecolor{pair}{HTML}{AC491B}
\definecolor{dark}{HTML}{172E40}
\fill[black!5,rounded corners=2pt] (4.56,-3.08) rectangle (7.45,1.46);
\node[font=\bfseries\small,text=walk,anchor=west] at (-1.68,2.64) {5 pairs read};
\node[font=\bfseries\small,text=black!64] at (6,2.64) {3 skipped};
\foreach \i/\a/\b in {0/1/2,1/2/3,2/1/2,3/3/1,4/2/1,5/1/4,6/4/2,7/2/3}{
 \node[font=\footnotesize,text=black!70] at (\i,1.88) {\i};
 \node[box,text=dark] (A\i) at (\i,1) {\a};
 \node[box,text=dark] (B\i) at (\i,-1) {\b};
}
\node[anchor=east] at (-.47,1.88) {Position};
\node[anchor=east] at (-.47,1) {$A$};
\node[anchor=east] at (-.47,-1) {$B$};
\foreach \i/\c in {A0/walk,B4/walk,A2/pair,B3/pair}{
 \node[box,fill=\c!10,draw=\c,thick,text=\c,font=\bfseries] at (\i) {1};}
\draw[walk,very thick,->,rounded corners=2pt] (A0.south) -- (0,.2) -- (4,.2) -- (B4.north);
\draw[pair,thick,->,rounded corners=2pt,preaction={draw=white,line width=3.4pt,arrows=-}] (A2.south) -- (2,-.21) -- (3,-.21) -- (B3.north);
\node[font=\footnotesize,anchor=east] at (-.47,-2.42) {Walk $W$};
\draw[black!28] (3.58,-3.05)--(4.39,-3.05);
\draw[walk,very thick] (0,-2.43)--(1,-2.43)--(2,-1.81)--(3,-2.43)--(4,-3.05);
\foreach \j/\v in {0/1,1/1,2/2,3/1,4/0}{
 \fill[walk] (\j,{-3.05+.62*\v}) circle (1.85pt);
 \node[below,font=\footnotesize] at (\j,{-3.11+.62*\v}) {\v};}
\node[anchor=west,text=walk,font=\footnotesize\bfseries] at (4.76,-2.46) {First return};
\draw[walk,->] (4.91,-2.73) -- (4.18,-3.00);
\end{tikzpicture}

%% file: figures/agreement.tex
\begin{tikzpicture}[x=\figx,y=1cm,font=\footnotesize,line join=round,line cap=round]
\definecolor{ring}{HTML}{008A7E}\definecolor{ink}{HTML}{172E40}\definecolor{plug}{HTML}{6B7280}
\draw[black!35,line width=.4pt] (0,0.000)--(6.780,0.000);
\node[anchor=east,text=ink,inner sep=3pt] at (0,0.000) {40};
\draw[black!12,line width=.4pt] (0,0.950)--(6.780,0.950);
\node[anchor=east,text=ink,inner sep=3pt] at (0,0.950) {45};
\draw[black!12,line width=.4pt] (0,1.900)--(6.780,1.900);
\node[anchor=east,text=ink,inner sep=3pt] at (0,1.900) {50};
\draw[black!12,line width=.4pt] (0,2.850)--(6.780,2.850);
\node[anchor=east,text=ink,inner sep=3pt] at (0,2.850) {55};
\draw[black!12,line width=.4pt] (0,3.800)--(6.780,3.800);
\node[anchor=east,text=ink,inner sep=3pt] at (0,3.800) {60};
\node[anchor=north,text=ink,inner sep=3pt] at (0.150,0) {2};
\node[anchor=north,text=ink,inner sep=3pt] at (1.230,0) {4};
\node[anchor=north,text=ink,inner sep=3pt] at (2.310,0) {8};
\node[anchor=north,text=ink,inner sep=3pt] at (3.390,0) {16};
\node[anchor=north,text=ink,inner sep=3pt] at (4.470,0) {32};
\node[anchor=north,text=ink,inner sep=3pt] at (5.550,0) {64};
\node[anchor=north,text=ink,inner sep=3pt] at (6.630,0) {128};
\node[anchor=north,text=ink] at (3.390,-.36) {Expected sample size (log scale)};
\node[rotate=90,anchor=south,text=ink] at (-.52,1.900) {Agreement (\%)};
\draw[ink,line width=.7pt] (0,3.673)--(6.780,3.673);
\node[anchor=south west,text=ink,inner sep=2pt] at (0,3.673) {Maximum over all couplings, 59.3};
\draw[ring,dashed,line width=.9pt] (0.150,0.437)--(1.230,1.207)--(2.310,1.963)--(3.390,2.585)--(4.470,3.029)--(5.550,3.311)--(6.630,3.475);
\draw[plug,line width=.9pt] (0.860,0.516)--(1.655,1.593)--(2.512,2.355)--(3.422,2.891);
\draw[ring,line width=1.3pt] (0.150,0.437)--(0.860,1.207)--(1.655,1.963)--(2.512,2.585)--(3.422,3.029)--(4.380,3.311)--(5.370,3.475);
\filldraw[draw=ring,fill=white,line width=.8pt] (1.230,1.207) circle (1.9pt);
\filldraw[draw=ring,fill=white,line width=.8pt] (2.310,1.963) circle (1.9pt);
\filldraw[draw=ring,fill=white,line width=.8pt] (3.390,2.585) circle (1.9pt);
\filldraw[draw=ring,fill=white,line width=.8pt] (4.470,3.029) circle (1.9pt);
\filldraw[draw=ring,fill=white,line width=.8pt] (5.550,3.311) circle (1.9pt);
\filldraw[draw=ring,fill=white,line width=.8pt] (6.630,3.475) circle (1.9pt);
\filldraw[draw=white,fill=plug,line width=.4pt] (0.860,0.516) +(90:2.9pt)--+(210:2.9pt)--+(330:2.9pt)--cycle;
\filldraw[draw=white,fill=plug,line width=.4pt] (1.655,1.593) +(90:2.9pt)--+(210:2.9pt)--+(330:2.9pt)--cycle;
\filldraw[draw=white,fill=plug,line width=.4pt] (2.512,2.355) +(90:2.9pt)--+(210:2.9pt)--+(330:2.9pt)--cycle;
\filldraw[draw=white,fill=plug,line width=.4pt] (3.422,2.891) +(90:2.9pt)--+(210:2.9pt)--+(330:2.9pt)--cycle;
\filldraw[draw=white,fill=ring,line width=.4pt] (0.150,0.437) circle (2.3pt);
\filldraw[draw=white,fill=ring,line width=.4pt] (0.860,1.207) circle (2.3pt);
\filldraw[draw=white,fill=ring,line width=.4pt] (1.655,1.963) circle (2.3pt);
\filldraw[draw=white,fill=ring,line width=.4pt] (2.512,2.585) circle (2.3pt);
\filldraw[draw=white,fill=ring,line width=.4pt] (3.422,3.029) circle (2.3pt);
\filldraw[draw=white,fill=ring,line width=.4pt] (4.380,3.311) circle (2.3pt);
\filldraw[draw=white,fill=ring,line width=.4pt] (5.370,3.475) circle (2.3pt);
\node[anchor=south east,text=ink,inner sep=3pt] at (2.512,2.585) {LCM};
\node[anchor=north west,text=ink,inner sep=3pt] at (4.470,3.009) {Full-batch matching};
\node[anchor=north west,text=ink,inner sep=3pt] at (0.860,0.516) {Plug-in (biased)};
\draw[ink,<->,line width=.5pt,shorten <=3pt,shorten >=3pt] (3.422,3.029)--(4.470,3.029);
\end{tikzpicture}

%% file: figures/picks.tex
\begin{tikzpicture}[x=\figx,y=1cm,font=\footnotesize,line join=round,line cap=round]
\definecolor{ring}{HTML}{008A7E}\definecolor{ink}{HTML}{172E40}\definecolor{upd}{HTML}{5B6B7A}\definecolor{luck}{HTML}{F0C08A}\definecolor{rd}{HTML}{7A4FB5}\definecolor{bl}{HTML}{C2571A}
\draw[black!12,line width=.4pt] (0.193,0)--(0.193,3.360);\node[anchor=north,text=ink,inner sep=3pt] at (0.193,0) {$-80$};
\draw[black!12,line width=.4pt] (0.675,0)--(0.675,3.360);
\draw[black!12,line width=.4pt] (1.156,0)--(1.156,3.360);\node[anchor=north,text=ink,inner sep=3pt] at (1.156,0) {$-40$};
\draw[black!12,line width=.4pt] (1.638,0)--(1.638,3.360);
\draw[black!60,line width=.4pt] (2.120,0)--(2.120,3.360);\node[anchor=north,text=ink,inner sep=3pt] at (2.120,0) {$0$};
\draw[black!12,line width=.4pt] (2.602,0)--(2.602,3.360);
\draw[black!12,line width=.4pt] (3.143,0)--(3.143,3.360);\node[anchor=north,text=ink,inner sep=3pt] at (3.143,0) {$-80$};
\draw[black!12,line width=.4pt] (3.625,0)--(3.625,3.360);
\draw[black!12,line width=.4pt] (4.106,0)--(4.106,3.360);\node[anchor=north,text=ink,inner sep=3pt] at (4.106,0) {$-40$};
\draw[black!12,line width=.4pt] (4.588,0)--(4.588,3.360);
\draw[black!60,line width=.4pt] (5.070,0)--(5.070,3.360);\node[anchor=north,text=ink,inner sep=3pt] at (5.070,0) {$0$};
\draw[black!12,line width=.4pt] (5.552,0)--(5.552,3.360);
\node[anchor=east,text=ink,inner sep=4pt] at (0,3.000) {FP8};
\draw[ring!55,line width=.8pt] (2.120,3.170)--(0.873,3.170);\filldraw[draw=white,fill=ring,line width=.3pt] (0.873,3.170) circle (2.5pt);
\draw[rd!55,line width=.8pt] (2.120,3.000)--(1.022,3.000);\filldraw[draw=rd,fill=white,line width=.8pt] (1.022,3.000) +(-1.85pt,-1.85pt) rectangle +(1.85pt,1.85pt);
\draw[bl!55,line width=.8pt] (2.120,2.830)--(1.990,2.830);\filldraw[draw=white,fill=bl,line width=.3pt] (1.990,2.830) +(90:3pt)--+(210:3pt)--+(330:3pt)--cycle;
\draw[ring!55,line width=.8pt] (5.070,3.170)--(3.147,3.170);\filldraw[draw=white,fill=ring,line width=.3pt] (3.147,3.170) circle (2.5pt);
\draw[rd!55,line width=.8pt] (5.070,3.000)--(3.205,3.000);\filldraw[draw=rd,fill=white,line width=.8pt] (3.205,3.000) +(-1.85pt,-1.85pt) rectangle +(1.85pt,1.85pt);
\draw[bl!55,line width=.8pt] (5.070,2.830)--(3.610,2.830);\filldraw[draw=white,fill=bl,line width=.3pt] (3.610,2.830) +(90:3pt)--+(210:3pt)--+(330:3pt)--cycle;
\draw[black!10,line width=.3pt] (-2.4,2.670)--(5.600,2.670);
\node[anchor=east,text=ink,inner sep=4pt] at (0,2.340) {INT4 (AWQ)};
\draw[ring!55,line width=.8pt] (2.120,2.510)--(1.102,2.510);\filldraw[draw=white,fill=ring,line width=.3pt] (1.102,2.510) circle (2.5pt);
\draw[rd!55,line width=.8pt] (2.120,2.340)--(1.240,2.340);\filldraw[draw=rd,fill=white,line width=.8pt] (1.240,2.340) +(-1.85pt,-1.85pt) rectangle +(1.85pt,1.85pt);
\draw[bl!55,line width=.8pt] (2.120,2.170)--(1.586,2.170);\filldraw[draw=white,fill=bl,line width=.3pt] (1.586,2.170) +(90:3pt)--+(210:3pt)--+(330:3pt)--cycle;
\draw[ring!55,line width=.8pt] (5.070,2.510)--(3.405,2.510);\filldraw[draw=white,fill=ring,line width=.3pt] (3.405,2.510) circle (2.5pt);
\draw[rd!55,line width=.8pt] (5.070,2.340)--(3.476,2.340);\filldraw[draw=rd,fill=white,line width=.8pt] (3.476,2.340) +(-1.85pt,-1.85pt) rectangle +(1.85pt,1.85pt);
\draw[bl!55,line width=.8pt] (5.070,2.170)--(3.665,2.170);\filldraw[draw=white,fill=bl,line width=.3pt] (3.665,2.170) +(90:3pt)--+(210:3pt)--+(330:3pt)--cycle;
\draw[black!10,line width=.3pt] (-2.4,2.010)--(5.600,2.010);
\node[anchor=east,text=ink,inner sep=4pt] at (0,1.680) {added prompt line};
\draw[ring!55,line width=.8pt] (2.120,1.850)--(1.244,1.850);\filldraw[draw=white,fill=ring,line width=.3pt] (1.244,1.850) circle (2.5pt);
\draw[rd!55,line width=.8pt] (2.120,1.680)--(1.336,1.680);\filldraw[draw=rd,fill=white,line width=.8pt] (1.336,1.680) +(-1.85pt,-1.85pt) rectangle +(1.85pt,1.85pt);
\draw[bl!55,line width=.8pt] (2.120,1.510)--(1.533,1.510);\filldraw[draw=white,fill=bl,line width=.3pt] (1.533,1.510) +(90:3pt)--+(210:3pt)--+(330:3pt)--cycle;
\draw[ring!55,line width=.8pt] (5.070,1.850)--(3.490,1.850);\filldraw[draw=white,fill=ring,line width=.3pt] (3.490,1.850) circle (2.5pt);
\draw[rd!55,line width=.8pt] (5.070,1.680)--(3.530,1.680);\filldraw[draw=rd,fill=white,line width=.8pt] (3.530,1.680) +(-1.85pt,-1.85pt) rectangle +(1.85pt,1.85pt);
\draw[bl!55,line width=.8pt] (5.070,1.510)--(3.646,1.510);\filldraw[draw=white,fill=bl,line width=.3pt] (3.646,1.510) +(90:3pt)--+(210:3pt)--+(330:3pt)--cycle;
\draw[black!10,line width=.3pt] (-2.4,1.350)--(5.600,1.350);
\node[anchor=east,text=ink,inner sep=4pt] at (0,1.020) {larger model};
\draw[ring!55,line width=.8pt] (2.120,1.190)--(1.253,1.190);\filldraw[draw=white,fill=ring,line width=.3pt] (1.253,1.190) circle (2.5pt);
\draw[rd!55,line width=.8pt] (2.120,1.020)--(1.299,1.020);\filldraw[draw=rd,fill=white,line width=.8pt] (1.299,1.020) +(-1.85pt,-1.85pt) rectangle +(1.85pt,1.85pt);
\draw[bl!55,line width=.8pt] (2.120,0.850)--(1.357,0.850);\filldraw[draw=white,fill=bl,line width=.3pt] (1.357,0.850) +(90:3pt)--+(210:3pt)--+(330:3pt)--cycle;
\draw[ring!55,line width=.8pt] (5.070,1.190)--(4.079,1.190);\filldraw[draw=white,fill=ring,line width=.3pt] (4.079,1.190) circle (2.5pt);
\draw[rd!55,line width=.8pt] (5.070,1.020)--(4.119,1.020);\filldraw[draw=rd,fill=white,line width=.8pt] (4.119,1.020) +(-1.85pt,-1.85pt) rectangle +(1.85pt,1.85pt);
\draw[bl!55,line width=.8pt] (5.070,0.850)--(4.172,0.850);\filldraw[draw=white,fill=bl,line width=.3pt] (4.172,0.850) +(90:3pt)--+(210:3pt)--+(330:3pt)--cycle;
\draw[black!10,line width=.3pt] (-2.4,0.690)--(5.600,0.690);
\node[anchor=east,text=ink,inner sep=4pt] at (0,0.360) {product order};
\draw[ring!55,line width=.8pt] (2.120,0.530)--(1.658,0.530);\filldraw[draw=white,fill=ring,line width=.3pt] (1.658,0.530) circle (2.5pt);
\draw[rd!55,line width=.8pt] (2.120,0.360)--(1.694,0.360);\filldraw[draw=rd,fill=white,line width=.8pt] (1.694,0.360) +(-1.85pt,-1.85pt) rectangle +(1.85pt,1.85pt);
\draw[bl!55,line width=.8pt] (2.120,0.190)--(1.742,0.190);\filldraw[draw=white,fill=bl,line width=.3pt] (1.742,0.190) +(90:3pt)--+(210:3pt)--+(330:3pt)--cycle;
\draw[ring!55,line width=.8pt] (5.070,0.530)--(4.072,0.530);\filldraw[draw=white,fill=ring,line width=.3pt] (4.072,0.530) circle (2.5pt);
\draw[rd!55,line width=.8pt] (5.070,0.360)--(4.097,0.360);\filldraw[draw=rd,fill=white,line width=.8pt] (4.097,0.360) +(-1.85pt,-1.85pt) rectangle +(1.85pt,1.85pt);
\draw[bl!55,line width=.8pt] (5.070,0.190)--(4.162,0.190);\filldraw[draw=white,fill=bl,line width=.3pt] (4.162,0.190) +(90:3pt)--+(210:3pt)--+(330:3pt)--cycle;
\node[anchor=south,text=ink,inner sep=2pt] at (1.325,3.380) {each product once};
\node[anchor=south,text=ink,inner sep=2pt] at (4.275,3.380) {every pair in full};
\node[anchor=north,text=ink] at (2.800,-.34) {Cost of LCM relative to CRN (\%)};
\filldraw[draw=white,fill=ring,line width=.3pt] (-2.200,4.020) circle (2.5pt);\node[anchor=west,text=ink,inner sep=3pt] at (-2.120,4.020) {one by one};
\filldraw[draw=rd,fill=white,line width=.8pt] (0.350,4.020) +(-1.85pt,-1.85pt) rectangle +(1.85pt,1.85pt);\node[anchor=west,text=ink,inner sep=3pt] at (0.430,4.020) {in rounds};
\filldraw[draw=white,fill=bl,line width=.3pt] (2.600,4.020) +(90:3pt)--+(210:3pt)--+(330:3pt)--cycle;\node[anchor=west,text=ink,inner sep=3pt] at (2.680,4.020) {all in one batch};
\end{tikzpicture}

%% file: figures/timing.tex
\begin{tikzpicture}[x=\figx,y=1cm,font=\footnotesize,line join=round,line cap=round]
\definecolor{ring}{HTML}{008A7E}\definecolor{ink}{HTML}{172E40}\definecolor{plug}{HTML}{6B7280}
\draw[black!35,line width=.4pt] (0.000,0)--(0.000,3.450);\node[anchor=north,text=ink,inner sep=3pt] at (0.000,0) {0};
\draw[black!12,line width=.4pt] (0.786,0)--(0.786,3.450);\node[anchor=north,text=ink,inner sep=3pt] at (0.786,0) {20};
\draw[black!12,line width=.4pt] (1.571,0)--(1.571,3.450);\node[anchor=north,text=ink,inner sep=3pt] at (1.571,0) {40};
\draw[black!12,line width=.4pt] (2.357,0)--(2.357,3.450);\node[anchor=north,text=ink,inner sep=3pt] at (2.357,0) {60};
\draw[black!55,line width=.4pt] (3.459,0)--(3.459,3.450);\node[anchor=north,text=ink,inner sep=3pt] at (3.459,0) {0};
\draw[black!12,line width=.4pt] (4.505,0)--(4.505,3.450);\node[anchor=north,text=ink,inner sep=3pt] at (4.505,0) {10};
\draw[black!12,line width=.4pt] (5.552,0)--(5.552,3.450);\node[anchor=north,text=ink,inner sep=3pt] at (5.552,0) {20};
\node[anchor=east,text=ink,inner sep=4pt] at (0,3.170) {GCC};
\draw[ring,line width=1pt] (2.062,3.170)--(2.117,3.170);\filldraw[draw=white,fill=ring,line width=.4pt] (2.090,3.170) circle (2.4pt);
\draw[plug,line width=1pt] (3.632,3.170)--(3.816,3.170);
\filldraw[draw=white,fill=plug,line width=.4pt] (3.725,3.170) +(90:2.9pt)--+(210:2.9pt)--+(330:2.9pt)--cycle;
\node[anchor=east,text=ink,inner sep=4pt] at (0,2.580) {SQLite, retrain};
\draw[ring,line width=1pt] (1.705,2.580)--(1.972,2.580);\filldraw[draw=white,fill=ring,line width=.4pt] (1.839,2.580) circle (2.4pt);
\draw[plug,line width=1pt] (4.107,2.710)--(4.273,2.710);
\filldraw[draw=white,fill=plug,line width=.4pt] (4.189,2.710) +(90:2.9pt)--+(210:2.9pt)--+(330:2.9pt)--cycle;
\draw[plug,line width=1pt] (3.700,2.450)--(3.802,2.450);
\filldraw[draw=plug,fill=white,line width=.7pt] (3.749,2.450) +(90:2.9pt)--+(210:2.9pt)--+(330:2.9pt)--cycle;
\node[anchor=east,text=ink,inner sep=4pt] at (0,1.990) {SQLite, replace};
\draw[ring,line width=1pt] (1.784,1.990)--(2.047,1.990);\filldraw[draw=white,fill=ring,line width=.4pt] (1.917,1.990) circle (2.4pt);
\draw[plug,line width=1pt] (4.134,2.120)--(4.301,2.120);
\filldraw[draw=white,fill=plug,line width=.4pt] (4.217,2.120) +(90:2.9pt)--+(210:2.9pt)--+(330:2.9pt)--cycle;
\draw[plug,line width=1pt] (3.656,1.860)--(3.754,1.860);
\filldraw[draw=plug,fill=white,line width=.7pt] (3.704,1.860) +(90:2.9pt)--+(210:2.9pt)--+(330:2.9pt)--cycle;
\node[anchor=east,text=ink,inner sep=4pt] at (0,1.400) {Azure, retrain};
\draw[ring,line width=1pt] (1.285,1.400)--(2.098,1.400);\filldraw[draw=white,fill=ring,line width=.4pt] (1.736,1.400) circle (2.4pt);
\draw[plug,line width=1pt] (3.764,1.400)--(5.779,1.400);
\filldraw[draw=white,fill=plug,line width=.4pt] (4.758,1.400) +(90:2.9pt)--+(210:2.9pt)--+(330:2.9pt)--cycle;
\node[anchor=east,text=ink,inner sep=4pt] at (0,0.810) {Azure, replace};
\draw[ring,line width=1pt] (1.638,0.810)--(2.436,0.810);\filldraw[draw=white,fill=ring,line width=.4pt] (2.074,0.810) circle (2.4pt);
\draw[plug,line width=1pt] (3.371,0.810)--(5.283,0.810);
\filldraw[draw=white,fill=plug,line width=.4pt] (4.352,0.810) +(90:2.9pt)--+(210:2.9pt)--+(330:2.9pt)--cycle;
\node[anchor=east,text=ink,inner sep=4pt] at (0,0.220) {Azure, small};
\draw[ring,line width=1pt] (1.587,0.220)--(2.117,0.220);\filldraw[draw=white,fill=ring,line width=.4pt] (1.882,0.220) circle (2.4pt);
\draw[plug,line width=1pt] (4.076,0.350)--(5.269,0.350);
\filldraw[draw=white,fill=plug,line width=.4pt] (4.662,0.350) +(90:2.9pt)--+(210:2.9pt)--+(330:2.9pt)--cycle;
\draw[plug,line width=1pt] (4.244,0.090)--(5.311,0.090);
\filldraw[draw=plug,fill=white,line width=.7pt] (4.767,0.090) +(90:2.9pt)--+(210:2.9pt)--+(330:2.9pt)--cycle;
\node[anchor=north,text=ink] at (1.375,-.34) {Time saved (\%)};
\node[anchor=north,text=ink] at (4.610,-.34) {Difference (pp)};
\node[anchor=south,text=ink,inner sep=2pt] at (1.375,3.470) {LCM};
\node[anchor=south,text=ink,inner sep=2pt] at (4.610,3.470) {LCM $-$ plug-in};
\filldraw[draw=white,fill=plug,line width=.4pt] (2.350,4.070) +(90:2.9pt)--+(210:2.9pt)--+(330:2.9pt)--cycle;\node[anchor=west,text=ink,inner sep=3pt] at (2.400,4.070) {equal size};
\filldraw[draw=plug,fill=white,line width=.7pt] (4.300,4.070) +(90:2.9pt)--+(210:2.9pt)--+(330:2.9pt)--cycle;\node[anchor=west,text=ink,inner sep=3pt] at (4.350,4.070) {both tuned};
\end{tikzpicture}

%% file: content/disclosure.tex
\section*{AI Disclosure Statement}
The authors conceived the initial idea and directed the project. They used AI agents as tools throughout, including for the experimental design, proofs, code, experiments, analysis and writing. The theorems were verified in Lean~4, and the authors reviewed the text and the experimental design. The authors take full responsibility for the paper.

%% file: content/appendix.tex
\section*{Overview of the Appendix}
\begin{description}
\item[Appendix~\ref{app:proofs}, p.~\pageref{app:proofs}.] Proofs for the fixed sample budget, the lazy matcher, common random numbers, equal distributions and the expected sample size.
\item[Appendix~\ref{app:setup}, p.~\pageref{app:setup}.] Protocols for the stored answers, the two tasks with a language model and the timed workloads.
\item[Appendix~\ref{app:all}, p.~\pageref{app:all}.] Full results in the same order. Appendix~\ref{app:plugin} defines the plug-in coupling, and Appendix~\ref{app:pays} shows when LCM lowers the cost and when another method does better.
\end{description}

\section{Proofs}\label{app:proofs}
\subsection{The fixed sample budget (\cref{thm:cap})}\label{app:cap}
\paragraph{The comparison of coefficients.}
The proof of \cref{thm:cap} compares the coefficients of a polynomial. Let $S$ be a finite set of outcomes that contains the supports of $P$ and $Q$. Written out, exactness gives for every outcome $i$
\[
\sum_{(N,M)} \tbinom{H}{N}\tbinom{H}{M}
\Bigl(f_i(N,M)-\tfrac{M_i}{H}\Bigr)
\prod_{x\in S}p_x^{N_x}q_x^{M_x}=0 ,
\]
where the sum runs over all count vectors on $S$. By scaling, the identity extends from probability vectors to all positive vectors. Distinct pairs of counts give distinct monomials, so $f_i(N,M)=M_i/H$. For $i\notin S$ this also follows from $f_i\ge0$ and $q_i=0$. A pair of counts contains at most $2H$ outcomes, so a suitable $S$ exists for every pair, also with countably many outcomes.

\paragraph{Monotonicity of $\mu_t$.}
Given $t+1$ i.i.d.\ pairs, let $(\widehat P^{(-j)}, \widehat Q^{(-j)})$ be the empirical distributions without pair $j$. Then $\widehat P_{t+1} = \frac{1}{t+1}\sum_j \widehat P^{(-j)}$ and likewise for $Q$ with the same $j$; joint convexity of $\TV$ and $\E\,\TV(\widehat P^{(-j)}, \widehat Q^{(-j)}) = \mu_t$ give $\mu_{t+1} \le \mu_t$. Since $\TV(\widehat P_t,\widehat Q_t) \to \TV(P,Q)$ a.s.\ and is bounded, $\mu_t \downarrow \TV(P,Q)$.

\subsection{The lazy matcher (\cref{lem:survival})}\label{app:lcm}
\begin{proof}[Proof of \cref{lem:survival}]
Write $H=h$ in this proof. Fix an outcome $i$ and $t \le H$. On positions $s = 0,\dots,t-1$ define $Z_s := \ind\{A_s = i\} - \ind\{B_s = i\} \in \{-1,0,1\}$; the $Z_s$ are i.i.d.\ ($A_0 = X \sim P$ is independent of the $B$'s and of the other positions).
The event ``$A_0 = i$ and the forward search has not succeeded within the first $t$ positions'' equals $\{Z_0 + \dots + Z_k \ge 1 \ \forall\, k < t\}$: if the partial sums stay positive then $Z_0 = 1$, i.e.\ $A_0 = i \neq B_0$; conversely, if $A_0 = i$, the walk after position $k$ is $W=Z_0 + \dots + Z_k$.
Writing $\xi_s := 1 - Z_s \in \{0,1,2\}$, the $\xi_s$ are exchangeable nonnegative integers, and Tak\'acs' ballot theorem \citep{takacs1962generalization} states $\Prb(\sum_{s \le k}\xi_s < k+1 \ \forall k < t \mid \sum_{s<t} \xi_s = t - m) = (m/t)_+$, i.e.\ $\Prb(\text{all partial sums of } Z \text{ positive} \mid \sum_{s<t} Z_s = m) = m_+/t$.
Hence the event has probability $\E(N_i - \widetilde N_i)_+/t$ with $N_i, \widetilde N_i$ the counts of $i$ among $A_0,\dots,A_{t-1}$ and $B_0,\dots,B_{t-1}$.
Summing over $i$ (the events are disjoint) and using $\sum_i (N_i - \widetilde N_i) = 0$, i.e.\ $\sum_i (N_i - \widetilde N_i)_+ = \frac12\sum_i |N_i - \widetilde N_i|$, the survival probability is $\frac{1}{2t}\sum_i \E|N_i - \widetilde N_i| = \mu_t(P,Q)$ (monotone convergence on $\N$).
The forward search reads position $t \ge 1$ iff $A_0$ is unmatched after the first $t$ positions, so the expected number of positions read is $1 + \sum_{t=1}^{H-1} \mu_t$.
If $A_0$ is unmatched after all $H$ positions, both batches are known and the completion needs no further samples; each position costs one sample per version, giving \eqref{eq:lcm_cost}.
Finally $\mu_t \ge \mu_H \ge \TV(P,Q)$ for $t < H$.
\end{proof}

\paragraph{LCM attains $\mu_H$ and is exact.}
For outcome $i$ the first-return matching on the circle pairs every $B$-occurrence of $i$ with an $A$-occurrence when $N_i \ge \widetilde N_i$ (and vice versa), so exactly $(N_i - \widetilde N_i)_+$ $A$'s with outcome $i$ and $(\widetilde N_i - N_i)_+$ $B$'s with outcome $i$ stay unmatched; an unmatched $A$ with outcome $i$ is completed to a $B$ with a different outcome.
Thus $\Prb(X \neq Y) = \Prb(A_0 \text{ unmatched}) = \mu_H$ by the lemma with $t = H$.
Forward and backward searches are inverse maps (the reversed arc of a first return is again a first return), so the matching together with a uniform bijection of unmatched indices is a bijection $\sigma$ of $\mathbb{Z}_H$ whose joint distribution with the circle is rotation-equivariant; hence $\Prb(Y = j) = \frac{1}{H}\E\#\{k : B_{\sigma(k)} = j\} = \frac{1}{H}\E\#\{l : B_l = j\} = q_j$.

\subsection{Common random numbers}\label{app:seeds}
If the random numbers that produced $X$ are on file, LCM can use pairs whose two samples share their random numbers, and its guarantees carry over.

\begin{lemma}[Common random numbers]\label{lem:seeds}
Let the pairs $(A_t,B_t)$ be i.i.d.\ with $A_t\sim P$ and $B_t\sim Q$ and any dependence inside a pair. Put $\widetilde\mu_t=\E\,\TV(\widehat P_t,\widehat Q_t)$ under this distribution. Then LCM$(h)$ returns $Y\sim Q$ with
\[
 \Prb(X\ne Y)=\widetilde\mu_h\le\widetilde\mu_1=\Prb(A_0\ne B_0),
\]
and $\widetilde\mu_h$ does not increase with $h$. It reads $1+\sum_{t=1}^{h-1}\widetilde\mu_t$ pairs on average.
\end{lemma}

\begin{proof}[Proof of \cref{lem:seeds}]
The proof of \cref{lem:survival} needs i.i.d.\ pairs but no independence inside a pair, so $X$ is unmatched after $t$ positions with probability $\widetilde\mu_t$. A rotation leaves the distribution of the circle unchanged and carries the matching and its completion along, so $Y\sim Q$. The empirical distributions of $t+1$ pairs are averages of those with one pair left out. As TV is jointly convex, $\widetilde\mu_{t+1}\le\widetilde\mu_t$.
\end{proof}

\paragraph{Random numbers that are lost.}
In \cref{lem:seeds} the first pair needs the random numbers that produced $X$. If they are lost and only the other pairs use common random numbers, the pairs are no longer identically distributed and the output distribution is in general wrong. They can be replaced by drawing new random numbers until $P$ returns $X$ again. This leaves the distribution of the first pair unchanged and takes on average as many samples as $P$ has outcomes, and many more when $X$ is rare.

\subsection{Equal distributions (\cref{prop:equal})}\label{app:thm1}
At equal distributions the mean distance between two batches is the mean fluctuation of the counts, and a normal limit gives its constant.

\begin{proof}[Proof of \cref{prop:equal}]
Let $a_i=p_i(1-p_i)$. Then $\mu_h=\frac1{2h}\sum_i\E|S_i|$, where $S_i$ is a sum of $h$ i.i.d.\ symmetric variables with values $\pm1$ of probability $a_i$ each and zero otherwise. By the central limit theorem and $\E S_i^2=2ha_i$, $\frac12\E|S_i|/\sqrt h\to\sqrt{a_i/\pi}$, and each term is at most $\sqrt{a_i/2}$. These bounds have a finite sum, so dominated convergence gives $\sqrt h\,\mu_h\to S/\sqrt\pi$. Since $\sum_{t<h}t^{-1/2}\sim2\sqrt h$, it follows that $c_h=1+\sum_{t<h}\mu_t\sim2S\sqrt{h/\pi}$.
\end{proof}

\paragraph{Two fair coins.}\label{app:coins}
Let both distributions put mass $1/2$ on each of two outcomes. Both outcomes have the same absolute difference of counts, so $\mu_h=\E|N_1-\widetilde N_1|/h$. Complementing the second count shows that $N_1-\widetilde N_1$ is distributed as $\Bin(2h,1/2)-h$. The sum over its positive values telescopes by $(j-h)\binom{2h}{j}=h\big[\binom{2h-1}{j-1}-\binom{2h-1}{j}\big]$, which gives
\[
 \mu_h=\frac{\E|\Bin(2h,1/2)-h|}{h}=\binom{2h}{h}\Big/4^h\sim\frac1{\sqrt{\pi h}} .
\]

\subsection{Expected sample size (\cref{thm:draws})}\label{app:draws}
Let $T=N_P+N_Q$ be the number of samples that an algorithm takes from $A$ and $B$, with $X$ included, and let $n=\E T$. For each outcome put $r_i=\Prb(X=Y=i)$ and $f_i=p_i-r_i$, so that $\sum_if_i=\varepsilon$. Sums run over the outcomes with $p_i>0$.

\begin{proposition}[Sample size and mismatch per outcome]\label{prop:keydraws}
Let $P=Q$ have at least two outcomes of positive mass. Every exact algorithm satisfies
\begin{equation}\label{eq:keydraws}
 n-1\ \ge\ \sum_i(1-p_i)\,\frac{r_i}{f_i}.
\end{equation}
If $P$ has $K$ outcomes, then $n\ge S^2/\varepsilon-(K-2)$.
\end{proposition}

Independent sampling attains equality in \eqref{eq:keydraws}. It has $n=2$ and $r_i=p_i^2$.

\begin{proof}
Let $n<\infty$. We change the two distributions slightly in opposite directions and use that the algorithm stays exact. Fix an outcome $i$ and write $p=p_i$. Put
\[
 \phi(j)=\frac{\ind\{j=i\}-p}{\sqrt{p(1-p)}},\qquad b=\phi(i)=\sqrt{\frac{1-p}p},\qquad \psi(s)=\ln\E_Pe^{s\phi},
\]
so that $\psi(s)=s^2/2+O(|s|^3)$. Let $Z$ be the sum of $\phi$ over the samples from $A$, including $X$, minus its sum over the samples from $B$. For small $s$ of either sign let $P_s$ and $Q_s$ have densities $e^{s\phi-\psi(s)}$ and $e^{-s\phi-\psi(-s)}$ with respect to $P$.

Consider the event $E=\{X=i\}$ with $\sigma=1$, or $E=\{Y=i\}$ with $\sigma=-1$. Under $P_s,Q_s$ its probability changes by the factor $e^{\sigma sb-\psi(\sigma s)}$, for $Y$ because the algorithm is exact. Conditional on $E$, the log-likelihood ratio of the whole run is therefore
\[
 u_s=s(Z-\sigma b)-N_P\psi(s)-N_Q\psi(-s)+\psi(\sigma s).
\]
Write $\E_E$ for the expectation given $E$. Since the algorithm stops almost surely under $P_s,Q_s$ as well, $\E_Ee^{u_s}=1$ and hence $\E_Eu_s\le0$. Dividing by $s$ and letting $s\to0$ from both sides gives $\E_EZ=\sigma b$. The variable $2(e^{u_s}-1-u_s)/s^2$ is not negative and tends to $(Z-\sigma b)^2$, so Fatou's lemma gives
\[
 \E_E(Z-\sigma b)^2\ \le\ \liminf_{s\to0}\frac{-2\,\E_Eu_s}{s^2}=\E_E(T-1).
\]

Now let $G=\{X=Y=i\}$. Under either conditioning it has probability $r_i/p$, and its indicator has variance $r_if_i/p^2$. Put $v_i=\E[(T-1)\ind\{X=i\}]$ and $w_i=\E[(T-1)\ind\{Y=i\}]$. Since $Z-\sigma b$ has conditional mean zero, the Cauchy--Schwarz inequality gives
\[
 \big|\E[\ind_G(Z-b)]\big|\le\sqrt{r_if_iv_i/p},\qquad
 \big|\E[\ind_G(Z+b)]\big|\le\sqrt{r_if_iw_i/p}.
\]
The difference of the two expectations is $2br_i$, so $2br_i\le\sqrt{r_if_i/p}\,(\sqrt{v_i}+\sqrt{w_i})$. Thus $f_i>0$, and squaring gives $(1-p)r_i/f_i\le(v_i+w_i)/2$. Summing over $i$ proves \eqref{eq:keydraws}, because $\sum_iv_i=\sum_iw_i=n-1$.

With $K$ outcomes the right side of \eqref{eq:keydraws} equals $\sum_ip_i(1-p_i)/f_i-(K-1)$, and $\varepsilon\sum_ip_i(1-p_i)/f_i\ge S^2$ by the Cauchy--Schwarz inequality.
\end{proof}

\begin{proof}[Proof of \cref{thm:draws} (i)]
Let the algorithm draw $\tau$ pairs and LCM$(H)$ draw $\tau_0$ pairs, the first of which contains $X$, so that $n=2\E\tau$ and $c_H=\E\tau_0$. After the stop, pad both streams to length $H$. Let $N,M$ be the count vectors, $F=\{X\ne Y\}$, and let $U=H-\tau$ and $U_0=H-\tau_0$ be the numbers of unread pairs. All counts on the common support have positive probability. By the proof of \cref{thm:cap}, an algorithm therefore attains $\mu_H$ only if
\begin{equation}\label{eq:pinned}
 \Prb(X=i,F\mid N,M)=\frac{(N_i-M_i)_+}H
\end{equation}
for every outcome $i$ and all counts. Fix $i$, write $p=p_i$, $q=q_i$ and $\delta_i=p-q$, and let $\Prb_i$ and $\E_i$ refer to the distribution given $X=i$. Let $W_t$ be the count of outcome $i$ in $A$ minus its count in $B$ after $t$ pairs, so that $W_H=N_i-M_i$. By \eqref{eq:pinned}, the pair $(W_H,\ind_F)$ has the same distribution given $X=i$ for every algorithm that attains $\mu_H$. LCM is one of them. It stops with $W_{\tau_0}=0$ on a match and with $U_0=0$ on a mismatch.

\emph{Matches.} The event $F$ is decided when the algorithm stops, and each later pair changes $W_t$ by $\delta_i$ on average. Comparing the algorithm with LCM gives
\begin{equation}\label{eq:leadmatch}
 \E_i[(W_\tau+\delta_iU)\ind_{F^c}]=\E_i[W_H\ind_{F^c}]=\delta_i\,\E_i[U_0\ind_{F^c}] .
\end{equation}
Let $p\ne q$ and $\theta=q(1-p)/[p(1-q)]$. A pair multiplies $\theta^{W_t}$ by a factor with mean one, so that $\E_i[\theta^{W_\tau}\ind_{F^c}]=\E_i[\theta^{W_H}\ind_{F^c}]$, and for LCM this is $\Prb_i(F^c)$. Jensen's inequality now gives $\delta_i\E_i[W_\tau\ind_{F^c}]\ge0$, because $\theta<1$ exactly when $\delta_i>0$. Inserting this into \eqref{eq:leadmatch} yields $\E_i[U\ind_{F^c}]\le\E_i[U_0\ind_{F^c}]$. If $p=q$, the same inequality follows with $W_t^2-2p(1-p)t$ in place of $\theta^{W_t}$. An algorithm that attains $\mu_H$ thus reads on average as many pairs as LCM before a match, or more, and can save samples only on mismatches: $\E\tau\ge c_H-\E[U\ind_F]$.

\emph{Mismatches.} By \eqref{eq:pinned}, the algorithm may declare a mismatch only if $N_i>M_i$ holds for every continuation, also if none of the unread samples from $A$ is $i$ and all of those from $B$ are. Hence $W_\tau\ge1+U$ on $F\cap\{X=i\}$. Since $\E_iW_H=1-p+\delta_iH$, \eqref{eq:leadmatch} gives $\E_i[W_H\ind_F]=1-p+\delta_i\E_i\tau_0$, and therefore
\begin{equation}\label{eq:unread}
 (1+\delta_i)\,\E_i[U\ind_F]\ \le\ \E_i[(W_\tau+\delta_iU)\ind_F]-\Prb_i(F)\ =\ 1-p+\delta_i\E_i\tau_0-\Prb_i(F).
\end{equation}
Let $\delta_+=\max_i(p_i-q_i)\ge0$. Then
\[
 \E_i[U\ind_F]<1+\frac{\delta_+}{1+\delta_+}\,\E_i\tau_0 .
\]
For $\delta_i\ge0$ this is clear from \eqref{eq:unread}. For $\delta_i<0$ the right side of \eqref{eq:unread} is below $1+\delta_i$, since $\E_i\tau_0\ge1$. Multiplying by $p_i$ and adding up gives $\E[U\ind_F]<1+\delta_+c_H/(1+\delta_+)$, and hence $n>2c_H/(1+\delta_+)-2$.

By exactness $\Prb(Y=i,F\mid N,M)=(M_i-N_i)_+/H$, so the same steps apply with the two versions and the roles of $X$ and $Y$ exchanged. They give the bound with $\max_i(q_i-p_i)$ in place of $\delta_+$.
\end{proof}

\paragraph{The factor $1+\delta$.}
For two outcomes the factor cannot be improved. Let LCM also stop as soon as $W_t$ exceeds the number of unread pairs, when $X$ can no longer find a match, and return the other outcome. The output is that of LCM. A pair changes $W_t-(H-t)$ by 0, 1 or 2, so this algorithm stops with $W_\tau\le2+U$, and \eqref{eq:unread} is an equality up to $\Prb_i(F)$. For fixed $P\ne Q$ it takes $(1+o(1))\,2c_H/(1+\delta)$ samples as $H\to\infty$. With more outcomes, knowing that $X$ has no match does not yet determine $Y$.

\begin{proof}[Proof of \cref{thm:draws} (ii), lower bounds]
Two outcomes are the case $K=2$. For any number of outcomes, \eqref{eq:keydraws} and the Cauchy--Schwarz inequality give
\[
 \varepsilon(n-1)\ \ge\ \Big(\sum_i\sqrt{(1-p_i)r_i}\Big)^2 .
\]
Since $f_i\le\varepsilon$, each $r_i$ tends to $p_i$ as $\varepsilon\to0$. The limit of every finite partial sum bounds $\liminf\varepsilon n$ from below, and letting the partial sum grow gives $\liminf\varepsilon n\ge S^2$.
\end{proof}

With two outcomes (ii) is also the Cram\'er--Rao bound for sequential samples \citep{wolfowitz1947efficiency}, applied to $\ind\{Y=1\}-\ind\{X=1\}$ as \citet{mendo2019asymptotically} applies it to the output of a Bernoulli factory. For $P\ne Q$ with masses $p,q$ of outcome 1 inside $(0,1)$ it reads
\[
 \varepsilon-(q-p)^2\ \ge\ \frac{p(1-p)}{\E N_P}+\frac{q(1-q)}{\E N_Q}.
\]

\begin{proof}[Proof of \cref{thm:draws} (ii), LCM with two outcomes]
Put $\alpha=4p(1-p)=S^2$ and $w=1-\alpha$. We show that $F_h=\mu_hc_h/\alpha$ is largest at $\alpha=1$. The difference of the counts of outcome 1 is a lazy symmetric walk that moves with probability $\alpha/2$ per position, and $\mu_t$ is the probability that it has not returned to zero by time $t$ (\cref{lem:survival}), with $\mu_0=1$. Its return probabilities have the generating function $((1-z)(1-wz))^{-1/2}$, so the renewal equation gives
\[
 R(z)=\sum_{t\ge0}\mu_tz^t=\sqrt{\frac{1-wz}{1-z}},\qquad (1-wz)R'(z)=\frac\alpha2\,\frac{R(z)}{1-z}.
\]
Comparing coefficients and using $c_h=\sum_{t<h}\mu_t$ yields
\begin{equation}\label{eq:twokeys}
 h\mu_h-w(h-1)\mu_{h-1}=\frac\alpha2\,c_h .
\end{equation}
At $\alpha=1$ this is $c_h=2h\mu_h$, and since $\mu_h=\binom{2h}h/4^h<1/\sqrt{\pi h}$ for two fair coins, $F_h=2h\mu_h^2<2/\pi$.

It remains to show that $F_h$ does not decrease in $\alpha$. This is clear for $h=1$, where $F_1=\frac12$. Let $g(k)$ be the probability that a simple walk started at 1 stays positive for $k$ moves, and let $J\sim\Bin(h-1,\alpha/2)$. Then $\mu_h=\frac\alpha2\E g(J)$ and $c_h=1+\E\sum_{k<J}g(k)$. For such binomial expectations $\alpha\,\partial_\alpha$ equals $h-1$ times the difference between the budgets $h$ and $h-1$, so
\[
 \alpha^2\,\partial_\alpha F_h=(h-1)\big[\mu_h\mu_{h-1}-(\mu_{h-1}-\mu_h)c_h\big].
\]
Put $e_1=0$ and $e_h=(h-1)(\mu_{h-1}/\mu_h-1)$. Inserting \eqref{eq:twokeys} for $h$ and for $h-1$ turns the bracket into $\frac{2w}\alpha\mu_h\mu_{h-1}(e_h-e_{h-1})$ and gives the recursion
\[
 e_h=\frac{(h-1)y_h}{h-y_h},\qquad y_h=\frac\alpha2+w\,e_{h-1}.
\]
Since $e_1=0$, induction gives $0\le y_h\le\frac12$ and $0\le e_h\le\frac12$. On this interval $(h-1)y/(h-y)$ does not decrease in $y$ or in $h$, so $e_2\ge e_1$ implies $e_{h+1}\ge e_h$ for all $h$ by induction, and the bracket is not negative. Hence $2\mu_hc_h<\frac4\pi S^2$ for every $h$.
\end{proof}

\paragraph{Samples and evaluations together.}
Let an evaluation cost $r$ samples, so that a request costs $n+r\varepsilon$ on average. As $r\to\infty$, algorithms with a cost of order $\sqrt r$ have $\varepsilon\to0$, and (ii) gives
\[
 n+r\varepsilon\ \ge\ (1-o(1))\frac{S^2}\varepsilon+r\varepsilon\ \ge\ (1-o(1))\,2S\sqrt r .
\]
By \cref{prop:equal}, LCM with $\mu_h\sim2S/\sqrt{\pi r}$ costs $(1+o(1))\,4S\sqrt{r/\pi}$, which is $2/\sqrt\pi<1.13$ times this bound.

\paragraph{Algorithms with fewer samples.}
The constant in (ii) cannot be improved for two outcomes, as the following algorithm shows. Draw one sample per version in each round, where the first round contains $X$, and let $W$ again be the number of samples equal to $X$ in $A$ minus the number in $B$. Return $Y=X$ when $W$ is zero and the other outcome when it reaches $\ell$. With $u=p(1-q)$, $v=q(1-p)$ and $\rho=v/u$, the gambler's ruin formula gives
\[
 \Prb(X=1,Y=0)=\frac{u(1-\rho)}{1-\rho^\ell},\qquad
 \Prb(X=0,Y=1)=\frac{u(1-\rho)\rho^\ell}{1-\rho^\ell},
\]
or $u/\ell$ for both if $u=v$. Their difference is $u-v=p-q$, so the algorithm is exact for all $P,Q$. For $P=Q$ it has mismatch probability $\varepsilon=2p(1-p)/\ell$ and takes $\ell$ rounds on average, so $n=2\ell=S^2/\varepsilon$. It works for two outcomes only, and its sample size has no upper bound. Tests have more outcomes and need a fixed budget. Under a budget, a small saving is possible as well. For two fair coins and $H=2$, LCM takes 3 samples on average, and reading $B$ first and $A$ only when a sample in $B$ needs a match returns the same output with 2.75.

\section{Protocols}\label{app:setup}
\subsection{Stored answers}\label{app:experiments}
\paragraph{Prompts and outcomes.}
We use the 300 prompts that the two public collections of \citet{borobia2026qvbon} share, with 32 stored answers per prompt from each model. Normalization lowercases an answer, removes whitespace, dollar signs and text wrappers, and writes numbers in one form. No answer can be parsed in 1,115 of the 9,600 outputs of Qwen2.5 and in 1,814 of those of Llama. Merged failures count as one outcome per prompt, and split failures are an outcome each. The mean TV is .4067 with merged and .4879 with split failures.

\paragraph{Computing agreement and expected sample size.}
The values for LCM and full-batch matching are exact. For each distinct pair of masses on the grid of multiples of $1/32$, set $u=p(1-q)$, $v=q(1-p)$, $w=1-u-v$. Let $f_t$ be the probability of a first return at length $t$ with an initial upward move, including the probability of that move. Put $f_1=0$. The generating function $F$ of these excursions satisfies $F=uvz^2+wzF+F^2$: after the initial move there is a return step, a hold, or a nested excursion. Taking the root vanishing at zero and differentiating the square root gives
\[
 f_2=uv,\qquad
 (t+1)f_{t+1}=(2t-1)wf_t-(t-2)(w^2-4uv)f_{t-1},\quad t\ge2 .
\]
The suboptimality gap of LCM$(t)$ is the sum over outcomes of $\min(u,v)-\sum_{j=2}^t f_j$, where each outcome starts on its minority side, since $\sum_i(u_i-v_i)_+=d$. Adding $d$ to the total and then summing over the smaller budgets gives $c_h$ from \cref{lem:survival}.

\subsection{Choices of a language model}\label{app:pickssetup}
\paragraph{Shopping task.}
In the Shopping Queries data \citep{reddy2022shopping} at least three annotators label each product of a query as fully relevant (\emph{exact}), a substitute, a complement or irrelevant. From the US queries with at least 12 labeled products we take 1,000 for the test and 300 others for the choice of the settings, and 12 products of each, all by a fixed hash. The model sees the title, brand, color and the first 200 characters of the bullet points of each product. It reasons about the query and then names one number, and the outcome is the product with this number. A choice scores one if the product is fully relevant and zero otherwise, and the preference for a pair is the score of the new choice minus that of the old one. Its mean is the change in the share of fully relevant products.

\paragraph{Model and updates.}
\Cref{tab:pickssettings} lists the six versions. All sample with temperature .6, top-$p$ .95 and top-$k$ 20, reason before they answer, and may write at most 4,096 tokens. The line added to the prompt reads ``If the query names a brand, size or color, the product must match it.''

\begin{table}[!htbp]
\centering
\caption{\textbf{Each update changes one thing, except that the INT4 version also computes in FP16 and with other kernels.} Versions in both tasks with a language model. GPU time is the mean per sample on one NVIDIA B300, measured on the 300 queries that served to choose the settings in the shopping task, with 256 requests at once.}\label{tab:pickssettings}
\small\setlength{\tabcolsep}{3pt}\renewcommand{\arraystretch}{1.12}
\begin{tabular*}{\linewidth}{@{\extracolsep{\fill}}lllllr@{}}
\toprule
Version & Change from the old version & Weights & Computation & Kernels & GPU s\\
\midrule
Old & none & Qwen3-8B & BF16 & default & .131\\
FP8 & BF16 to FP8 & Qwen3-8B-FP8 & BF16 & default & .123\\
INT4 (AWQ) & BF16 to INT4 & Qwen3-8B-AWQ & FP16 & batch-invariant & .281\\
Added prompt line & one line in the prompt & Qwen3-8B & BF16 & default & .145\\
Larger model & model & Qwen3-14B & BF16 & default & .118\\
Product order & products in BM25 order & Qwen3-8B & BF16 & default & .124\\
\bottomrule
\end{tabular*}
\end{table}

The two quantized versions are the public checkpoints of the Qwen team. FP8 is the E4M3 format with one scale per $128\times128$ block of weights, and the activations are quantized to FP8 as well. INT4 uses AWQ \citep{lin2024awq} on the weights alone, in groups of 128 with a zero point, and computes in FP16. The results of the INT4 version thus include the effect of FP16 and of its kernels. The larger model takes less time per sample than the old version because its answers are shorter, 1,597 tokens on average instead of 2,163.

\paragraph{Samples.}
Each version answers each query 1,024 times, and sample $i$ has the same seed in every version. Samples with the same index give common random numbers, and disjoint blocks give independent samples. Every method takes its samples from these pools without replacement, and all values are averages over 200 random splits. On the server a sample also depends on its batch: a second run of the old version with the same seeds gave the same choice in 1,229 of 1,280 samples.

\paragraph{Cost of a test.}
We report the cost of detecting a change of 1 pp in the mean preference with a two-sided test at 5\% and a power of 80\%. This takes $7.85\,V/.01^2$ queries, and at least 30, where $V$ is the variance of the estimate over queries. A test may repeat a query $m$ times with new samples. Let $T(i,j)$ be the number of repetitions that pair old choice $i$ with new choice $j$, minus the number with the two exchanged. The pair $\{i,j\}$ is judged once, if $T(i,j)\ne0$, and the estimate is the sum of $T(i,j)/m$ times the preferences. We try $m=1,2,4,\ldots,512$ and, for LCM, $h=4,8,\ldots,512$ with $mh\le1{,}024$. For each cost of a judgment and way of counting, every method gets the setting with the lowest cost on the 300 queries for the settings. One old choice is on file for every method. LCM is charged for the samples that it reads, at the measured GPU time and \$5 per GPU hour, so that a judgment at \$.37 costs as much as 1,735 samples. The 79 GPU hours for choosing the settings are not charged. Intervals are 95\% percentile intervals from 10,000 resamples of the queries, paired over methods, with the settings held fixed.

\paragraph{Cost of a judgment.}
\citet{gienapp2025crowd} paid \$3,672.54, with fees, for 1,352 pairs that five people judged each. A questionnaire with 15 pairs took 25 minutes and paid \$5.50. This gives \$2.72 per pair for five judges, \$.37 for one judge, and \$.11 for 30 seconds of work. If each product is charged once, a query costs half a judgment for each distinct product in its judged pairs. In the second way of counting every judged pair costs a full judgment.

\paragraph{Sampling in rounds.}
After rounds of 16, 16, 32, 64, \ldots\ samples the first 16, 32, 64, 128, \ldots\ pairs exist, never more than $h$, and LCM stops after the first round that contains the match of $X$. Its output is the same as when it samples one by one. Several repetitions of a query run side by side, and its rounds are the largest number among them. All samples of a started round are charged. The budgets and the numbers of repetitions are those of LCM one by one.

\paragraph{Invalid answers.}
An answer without a valid number is an outcome of its own and scores zero. In the shopping task a comparison that contains one is charged like any other, or for the one named product if each product is charged once. In the summary task it costs nothing. Two updates have fewer than 95\% valid answers, the added prompt line in the shopping task with 94.4\% and INT4 in the summary task with 93.5\%. All other versions give at least 95.8 and 98.7\%. Without these two updates three ranges of the body change: the share of lost pairs that are regressions is 1.4 to 2.0 times as high with LCM as with common random numbers, reweighting old labels costs 34 to 47\% less than LCM in the shopping task, and the net win rates of the two methods in the summary task differ by less than .1 points.

\paragraph{Summary task.}
In the comparisons published by \citet{stiennon2020learning}, people saw a post and two summaries and chose the better one. In 9,571 posts one person judged all six pairs of four different summaries. We take one such set per post, with 300 posts for tuning and 600 for the test, chosen by hash. The model reads the post and the four summaries in a fixed random order and names the best one. The updates are those of the shopping task, except that the added line reads ``A good summary says what the writer wants to know'' and that the new order is a second random one. The preference for a pair is the recorded choice of that person. In the whole data, two people who judged the same pair agree in 73.9\% of the cases. Every method has the setting that cost least on the tuning posts. A person who judges a second pair of the same post has already read the post, so we also count \$.25 for reading a post and \$.12 per pair, and in an extreme case \$.34 and \$.03. We estimated this split from the length of the texts.

\subsection{Timed workloads}\label{app:timedsetup}
On SQLite and Azure the policies follow a ridge regression that is fitted to past runs with random weights, a form of bootstrap. \emph{Retraining} adds 50\% more past runs, \emph{replacement} adds the same runs and also changes the bootstrap to Gaussian noise, and the \emph{small update} on Azure adds 10\% more runs.

\paragraph{GCC.}
The kernels are integer convolutions that read 8-bit inputs and return 32-bit outputs, and a configuration is one of 12 loop tiles. An evaluation compiles and links the kernel with GCC 11.4 at \texttt{-O2} and records the size of the \texttt{.text} section. The policies learn from nine layer shapes of MobileNet-v1. For a test shape we take the four nearest training shapes in squared distance of the $\log_2$ dimensions. To sample once, a policy resamples these four with replacement, proposes tiles uniformly with replacement, two under $P$ and three under $Q$, and returns the proposal with the smallest total training size on the resampled shapes. We test the policies on 230 layer shapes of ResNet-18 and ResNet-50, 23 of them at the usual input size of $224\times224$, in 144 passes or 33,120 requests per method. The new policy produces 335 bytes of code on average, and a fixed $1\times4$ tile 276 bytes.

\paragraph{SQLite.}
The database holds a synthetic star schema with two million fact rows and four dimension tables. A configuration is one of 48 join orders, forced in SQLite 3.37.2, and an evaluation runs the query and stores its result and the number of virtual machine steps. A ridge regression predicts the logarithm of these steps from past runs, each with one random order for one training query. $P$ uses 90 training queries and both updates use 135. To sample once, $P$ refits the regression with independent exponential weights on the rows, and so does $Q$ after retraining. After replacement $Q$ instead draws Gaussian coefficients around the fit to the same 135 rows, with the estimated covariance. The sample is the order with the lowest prediction. The updated policy needs .42 times the steps of the best fixed order.

The live test has ten trainings and 80 queries that are not used for training, with four repetitions, which gives 3,200 requests per method and update. The replay has 60 other trainings and 320 other queries. We ran each query three times with every order that a policy chooses with probability above $10^{-4}$, 2,806 pairs in total, and stored the median. Other orders get the mean time of the query. For each training, query and update we then make 200 calls of every method with live sampling. A call is charged its measured time for sampling and matching and, if it misses, the stored time of its outcome.

For the replay we tune LCM over every budget from 4 to 128, and the plug-in coupling and full-batch matching over every batch size from 4 to 256, on 12 more trainings and 80 more queries. The setting with the smallest mean time over both updates is $h=108$ for LCM, 38 samples per version for the plug-in coupling and a batch of 47 that includes $X$.

\paragraph{Azure.}
The 2023 Azure traces contain 8,819 coding and 19,366 conversation requests \citep{patel2024splitwise}. A configuration is one of 64 settings of a language model server, and an evaluation runs 12 simulations of a window of the trace in C++ with modeled hardware. The policies work as on SQLite, with a locally weighted ridge regression of throughput. $P$ uses four earlier blocks of each trace, and retraining and replacement use six, or 128 and 192 rows for each of eight combinations of trace and hardware profile. Ten trainings, 48 disjoint windows and six repetitions give 2,880 requests per method and update. The updated policies reach 97 to 98\% of the best throughput and the best fixed configuration 77\%.

The small update adds exactly 10\% of training data, from 1,280 to 1,408 rows. Ten trainings serve to choose the budgets of LCM and of the plug-in coupling, and 30 others to test them, on the same windows and with the same number of repetitions. An evaluation costs 229.5 samples, computed from stored times. The mean TV between $P$ and $Q$ is .114.

\paragraph{Cheap evaluations.}
In this workload an evaluation costs few samples. A language model proposes the training settings of a small neural network for 12 classification datasets from OpenML-CC18 \citep{bischl2021openml}. A configuration is one of 2,880 combinations of learning rate, weight decay, width, depth, dropout and batch size. One update adds two solved examples to the prompt of Qwen3-8B, and the other replaces Qwen3-4B by Qwen3-8B. Each version answers 4,096 times per dataset, and an invalid answer counts as a default configuration. Qwen3-8B gives 84\% valid answers with the examples and 99.8\% without them, and Qwen3-4B 30\%. A sample takes 8.5 and 8.0 ms of GPU time. An evaluation trains the network, with ten trainings sharing one GPU, and takes 126 and 110 ms, or 14.7 and 13.8 samples. The time per request is computed from the stored samples and these times.

\paragraph{PostgreSQL.}
For the test in which one set of sampled models serves a whole suite, we use hint selection in the style of Bao on published PostgreSQL latencies \citep{yi2025limeqo}. The policy fits boosted trees to a bootstrap sample of the last 2,000 executions and picks one of 49 hint sets for each query. All settings were fixed on the Join Order Benchmark, and the values are for the training queries of three other workloads.

\paragraph{Methods.}
Independent sampling draws $Y\sim Q$ once and reuses the stored result if $Y=X$. The other methods do the same with their $Y$, much as build systems such as Bazel skip a passed test when nothing it depends on has changed \citep{bazel2025manual}. Where the budget is not tuned, LCM uses $h=2$ to 64, and the body reports $h=16$ on GCC and 32 elsewhere. The plug-in coupling is that of Appendix~\ref{app:plugin}. At \emph{equal size} its two batches are sized to the expected sample size of LCM. We also give it 64, 256 or 1,024 samples per version in the live test on SQLite, and 32 or 64 after the small update on Azure.

\paragraph{LCM with common random numbers.}
Ten trainings serve to choose $h$ and 30 others to test it. Each test training covers 48 windows with six repetitions on Azure, or 80 queries with four on SQLite, and evaluations are charged their stored times. The random numbers of $X$ are stored with $X$, so the first pair costs one sample of $Q$ and none of $P$. The budget with the smallest mean time among $h=1$, which is common random numbers alone, 2, 4, 8, 16 and 32 is $h=8$ after the small update, 16 after retraining on Azure and 32 after retraining on SQLite.

\paragraph{Timing.}
Each run uses eight cores of an Intel Xeon 6747P. The time per request is that of one worker and covers sampling, matching and evaluation, but not training or the evaluation of $X$. The time per batch is the wall-clock time of a whole pass on GCC, of 80 queries on SQLite and of 48 windows on Azure. The cost of an evaluation is its mean time divided by that of one sample.

\paragraph{Intervals.}
All intervals are 95\% percentile intervals, paired over methods. On GCC we resample whole passes 40,000 times, and on SQLite and Azure trainings crossed with queries or windows 20,000 times.

\section{Full Results}\label{app:all}
\subsection{Stored answers: agreement and sample size}\label{app:rings}
Table~\ref{tab:rings} gives the values behind \cref{fig:agree}, where parse failures are merged into one outcome, and repeats them with each failed answer as an outcome of its own. LCM$(16)$ recovers 80\% of the possible gain over independent sampling either way. With failures merged, LCM$(2)$ costs less than independent sampling once an evaluation costs more than 28.3 samples, and LCM$(16)$ once it costs more than 105. The column \emph{Break-even} instead compares each budget with the one before it.

\begin{table}[!htbp]
\centering
\caption{\textbf{Small budgets recover most of the available agreement and beat the plug-in coupling.} Agreement $\Prb(X=Y)$ in \%, averaged over 300 prompts. \emph{Samples} is the expected total over both versions, including $X$. \emph{Break-even} is the cost of an evaluation, in samples, above which a row beats the row before it. \emph{Plug-in} is the agreement of the plug-in coupling at the same expected sample size, and \emph{Bias} the TV distance of its output from $Q$, in pp. Both are computed for $h\le16$.}
\label{tab:rings}
\small\renewcommand{\arraystretch}{1.12}
\setlength{\tabcolsep}{3pt}
\input{tables/rings}
\end{table}

\subsection{Stored answers: exact and plug-in coupling}\label{app:plugin}
\paragraph{A maximal kernel for two estimates.}
Draw $b$ fresh samples from each distribution, excluding $X$, with counts $A_i,B_i$. For $X=i$ return $i$ with probability
\[
 a_i=\begin{cases}
      \min(1,B_i/A_i),&A_i>0,\\
      \ind\{B_i>0\},&A_i=0 .
     \end{cases}
 \qquad
 R_i=\begin{cases}
       (B_i-A_i)_+/D,&D=\sum_j(B_j-A_j)_+>0,\\
       B_i/b,&D=0.
     \end{cases}
\]
Otherwise draw from $R$. With $X$ independent of both samples, the conditional output mass is
\[
 y_i=p_i a_i+R_i\sum_j p_j(1-a_j).
\]
The kernel is maximal for the two estimates, but its input is distributed as $P$ and not as $A/b$, which biases its output.

\paragraph{Counting $X$ as a sample.}
Instead, count $X$ among the $b$ first-side observations. Conditional on the counts, $X$ now has distribution $A/b$ by exchangeability. The same kernel matches mass $\min(A_i,B_i)/b$ at each outcome, and its residual supplies the rest of $B_i/b$. Averaging gives exactly $Q$, with mismatch probability $\mu_b$, just as for LCM$(b)$ in \cref{lem:survival}. LCM attains the same probability and can stop before it has read both batches.

\paragraph{Equal sample size and bias.}
For each $h$ we mix two adjacent sample sizes $b$, in the same proportion for all prompts, so that the plug-in coupling takes as many samples as LCM$(h)$ on average, including $X$. We then compute its agreement and the distance of its output from $Q$ exactly for each prompt, by summing over all counts of both samples, and average them over the prompts.

\subsection{Choices of a language model: all methods}\label{app:picks}
\Cref{tab:picksagree,tab:pickscount,tab:pickscost,tab:picksprice,tab:pickslost} give the results behind Section~\ref{sec:picks}, with the updates ordered by the distance between the two versions. For scale, two independent samples of the old version alone name different products on 32.3\% of the queries $[30.7,33.9]$, and with LCM$(256)$ its two choices differ on 3.4\% $[3.3,3.6]$.

\begin{table}[!htbp]
\centering
\caption{\textbf{With common random numbers the two versions agree about as often as with independent samples, and LCM comes close to the limit set by the update.} Share of queries on which the old and the new version choose the same product, in \%. \emph{Distance} is the share on which LCM$(512)$ still differs, which bounds the distance between the two versions from above. \emph{Chance} is the part of the differences under independent sampling that exceeds it, which is a lower bound. 1,000 queries.}\label{tab:picksagree}
\small\renewcommand{\arraystretch}{1.12}
\begin{tabular*}{\linewidth}{@{\extracolsep{\fill}}lrrrrrr@{}}
\toprule
Update & Independent & CRN & LCM$(256)$ & Distance & Chance & Valid answers\\
\midrule
FP8 & 67.0 & 67.4 & 92.0 & 7.5 & 77 & 96.3\\
INT4 (AWQ) & 63.7 & 63.7 & 84.8 & 15.0 & 59 & 98.2\\
Added prompt line & 62.1 & 62.1 & 79.6 & 20.2 & 47 & 94.4\\
Larger model & 58.6 & 58.6 & 70.6 & 29.3 & 29 & 99.2\\
Product order & 48.3 & 49.1 & 59.6 & 40.3 & 22 & 97.3\\
\bottomrule
\end{tabular*}
\end{table}

\paragraph{Judged pairs and products.}
\Cref{tab:pickscount} counts the human work that a test needs, at the settings that cost least at \$.37. The difference is smaller for products than for pairs, because common random numbers repeat each query many times and a person then sees the same products again. LCM spends more on samples, \$13 to \$42 per test against \$5 to \$20 for common random numbers when each product is charged once. The last column gives the cost of a judgment above which LCM costs less in this way of counting. Its interval ends at \$.13 or below after every update.

\begin{table}[!htbp]
\centering
\caption{\textbf{For the same precision, people judge fewer pairs and read fewer products with LCM after every update.} Human work needed to detect a change of 1 pp in the shopping task, with a power of 80\%. \emph{Products} counts each distinct product in the judged pairs of a query once, and an invalid answer names none. The third column of each half is LCM relative to common random numbers, in \%, with its 95\% interval. \emph{Equal cost} is in dollars per judgment. 1,000 queries. $^{\dagger}$Fewer than 95\% valid answers.}\label{tab:pickscount}
\small\setlength{\tabcolsep}{3pt}\renewcommand{\arraystretch}{1.12}
\begin{tabular*}{\linewidth}{@{\extracolsep{\fill}}lrrrrrrr@{}}
\toprule
& \multicolumn{3}{c}{Judged pairs} & \multicolumn{3}{c}{Products to read} & \\
\cmidrule(lr){2-4}\cmidrule(lr){5-7}
Update & LCM & CRN & \% & LCM & CRN & \% & Equal cost\\
\midrule
FP8 & 125 & 780 & $-$84 [$-$86, $-$82] & 232 & 560 & $-$59 [$-$64, $-$51] & $<$.01\\
INT4 (AWQ) & 412 & 1,606 & $-$74 [$-$76, $-$72] & 775 & 1,559 & $-$50 [$-$57, $-$42] & .04\\
Added prompt line$^{\dagger}$ & 845 & 2,612 & $-$68 [$-$70, $-$64] & 1,582 & 2,608 & $-$39 [$-$45, $-$31] & .01\\
Larger model & 1,397 & 2,516 & $-$44 [$-$48, $-$41] & 2,663 & 4,398 & $-$39 [$-$44, $-$33] & .03\\
Product order & 1,882 & 3,400 & $-$45 [$-$47, $-$42] & 3,643 & 4,740 & $-$23 [$-$31, $-$13] & .06\\
\bottomrule
\end{tabular*}
\end{table}

\paragraph{Costs at \$.37.}
\Cref{tab:pickscost} gives the cost of a test in dollars. Common random numbers cost least with many repetitions after small updates, whereas LCM needs one or two. If all $h$ samples come in one batch, LCM still costs less after every update and in both ways of counting. The saving is then smallest after the change to FP8 when each product is charged once, 5\%, with a 95\% interval from 19\% less to 15\% more. In the other nine cases the interval lies below zero.

\begin{table}[!htbp]
\centering
\caption{\textbf{Weighting the unmatched pairs costs about the same as LCM or more, and common random numbers cost more in both ways of counting.} Cost in dollars of detecting a change of 1 pp at \$.37 per judgment. $h$ is the budget of LCM and $m$ the number of repetitions per query of common random numbers, both with the lowest cost on the 300 queries for the settings, and $n$ is the number of queries that each of the two needs. \emph{One batch} is LCM when all $h$ samples of both versions are charged, with $h$ chosen again for this cost. \emph{Weighted pairs} is the estimate of Appendix~\ref{app:pays}, which gives an average and no output; from top to bottom it uses 256, 64, 64, 32 and 64 samples per version with $k=8$, 4, 4, 2 and 2. 1,000 queries. $^{\dagger}$Fewer than 95\% valid answers.}\label{tab:pickscost}
\small\setlength{\tabcolsep}{3pt}\renewcommand{\arraystretch}{1.12}
\begin{tabular*}{\linewidth}{@{\extracolsep{\fill}}lrrrrrrrr@{}}
\toprule
 & \multicolumn{4}{c}{LCM} & & \multicolumn{3}{c}{CRN}\\
\cmidrule(lr){2-5}\cmidrule(l){7-9}
Update & $h$ & $n$ & Cost & One batch & Weighted pairs & $m$ & $n$ & Cost\\
\midrule
\multicolumn{9}{@{}l}{\emph{Every judged pair is charged in full}}\\
FP8 & 256 & 1,573 & 60 & 117 & 74 & 128 & 179 & 296\\
INT4 (AWQ) & 128 & 2,637 & 185 & 250 & 209 & 16 & 742 & 600\\
Added prompt line$^{\dagger}$ & 64 & 3,972 & 335 & 398 & 358 & 16 & 1,168 & 973\\
Larger model & 64 & 4,675 & 548 & 584 & 591 & 1 & 6,069 & 932\\
Product order & 64 & 4,602 & 738 & 785 & 734 & 2 & 4,097 & 1,260\\
\addlinespace
\multicolumn{9}{@{}l}{\emph{Each product is charged once per query}}\\
FP8 & 256 & 1,573 & 56 & 110 & 70 & 256 & 155 & 117\\
INT4 (AWQ) & 128 & 2,637 & 176 & 238 & 197 & 64 & 484 & 305\\
Added prompt line$^{\dagger}$ & 64 & 2,355 & 319 & 379 & 328 & 64 & 845 & 502\\
Larger model & 64 & 4,675 & 524 & 559 & 564 & 8 & 2,123 & 819\\
Product order & 64 & 4,602 & 716 & 747 & 710 & 16 & 1,704 & 886\\
\bottomrule
\end{tabular*}
\end{table}

\begin{table}[!htbp]
\centering
\caption{\textbf{Most of the saving survives when a server samples in rounds.} Cost of LCM at \$.37 relative to common random numbers at their best number of repetitions, in \%, with 95\% intervals, when LCM samples one by one and when it samples in rounds of 16, 16, 32, 64 and so on. The last column gives the number of rounds per query: mean, 90\% quantile and maximum. \Cref{tab:prices} gives other costs of a judgment. 1,000 queries. $^{\dagger}$Fewer than 95\% valid answers.}\label{tab:picksprice}
\small\setlength{\tabcolsep}{3pt}\renewcommand{\arraystretch}{1.12}
\begin{tabular*}{\linewidth}{@{\extracolsep{\fill}}lrrr@{}}
\toprule
Update & One by one & In rounds & Number of rounds\\
\midrule
\multicolumn{4}{@{}l}{\emph{Every judged pair is charged in full}}\\
FP8 & $-$80 [$-$82, $-$77] & $-$77 [$-$80, $-$74] & 1.4 / 3 / 5\\
INT4 (AWQ) & $-$69 [$-$72, $-$66] & $-$66 [$-$69, $-$63] & 1.5 / 4 / 4\\
Added prompt line$^{\dagger}$ & $-$66 [$-$69, $-$62] & $-$64 [$-$67, $-$60] & 1.5 / 3 / 3\\
Larger model & $-$41 [$-$45, $-$38] & $-$39 [$-$43, $-$36] & 1.6 / 3 / 3\\
Product order & $-$41 [$-$44, $-$38] & $-$40 [$-$43, $-$37] & 1.8 / 3 / 3\\
\addlinespace
\multicolumn{4}{@{}l}{\emph{Each product is charged once per query}}\\
FP8 & $-$52 [$-$58, $-$43] & $-$46 [$-$52, $-$36] & 1.4 / 3 / 5\\
INT4 (AWQ) & $-$42 [$-$50, $-$33] & $-$37 [$-$45, $-$26] & 1.5 / 4 / 4\\
Added prompt line$^{\dagger}$ & $-$36 [$-$43, $-$28] & $-$33 [$-$39, $-$23] & 1.7 / 3 / 3\\
Larger model & $-$36 [$-$41, $-$29] & $-$34 [$-$39, $-$27] & 1.6 / 3 / 3\\
Product order & $-$19 [$-$27, $-$8] & $-$18 [$-$26, $-$7] & 1.8 / 3 / 3\\
\bottomrule
\end{tabular*}
\end{table}

\paragraph{Sampling in rounds.}
\Cref{tab:picksprice} gives the cost when a server samples in rounds. LCM then draws 27 to 39 pairs per query instead of 16 to 28 if every pair is charged in full, and its saving falls by 1 to 6 points. At \$.11 and \$2.72 per judgment (\cref{tab:prices}) the intervals also lie below zero, with one exception: at \$.11 in rounds after the new product order, LCM costs 8\% less $[-18,+4]$ when each product is charged once.

\paragraph{Finding regressions.}
We split the 1,024 samples of each version into two random halves, 200 times. One half gives the change in the share of fully relevant products on each query, and the other half gives the pairs. A query is a regression if the change is $-10$ points or less. This holds for 10\% of the queries after the added prompt line and for 2 to 5\% after the other four updates.

\Cref{tab:pickslost} compares the methods. With LCM a lost pair is a regression more often, and every regression found takes fewer judgments. Since LCM leaves fewer pairs to judge, one repetition of each query finds fewer of the regressions, 16 to 35\% instead of 28 to 39\%. With a limit of 5 or 20 points the results are the same, except that the two methods need about the same number of judgments per regression after the new product order with a limit of 5 points.

If the aim is only to find regressions, people can judge the queries on which the samples of the two versions differ most. Their lost pairs are regressions more often than those of LCM after every update, but the other queries then get no choice of the new version.

\begin{table}[!htbp]
\centering
\caption{\textbf{A lost pair is a regression more often with LCM than with common random numbers, and people judge fewer pairs per regression found.} A query is a regression if the share of fully relevant products falls by at least 10 points, and it is found if the new version loses at least one pair there. All methods use each query once, except \emph{CRN, repeated}. That row uses the number of repetitions with the lowest cost, 128, 16, 16, 1 and 2 from left to right. \emph{Weighted pairs} is the estimate of Appendix~\ref{app:pays}. \emph{Largest distance} samples like LCM, judges one pair on each of the queries on which the two batches differ most, as many as LCM judges, and returns no choice for the others. Brackets are 95\% intervals. 1,000 queries. $^{\dagger}$Fewer than 95\% valid answers.}\label{tab:pickslost}
\small\setlength{\tabcolsep}{3pt}\renewcommand{\arraystretch}{1.12}
\begin{tabular*}{\linewidth}{@{\extracolsep{\fill}}lrrrrr@{}}
\toprule
 & FP8 & INT4 & Prompt line$^{\dagger}$ & Larger model & Order\\
\midrule
\multicolumn{6}{@{}l}{\emph{Lost pairs that are regressions, \%}}\\
Independent sampling & 16.2 & 32.9 & 48.7 & 55.8 & 42.8\\
CRN & 16.2 & 32.9 & 48.7 & 55.7 & 43.2\\
LCM & 30.3 & 65.5 & 61.3 & 80.3 & 63.5\\
LCM $-$ CRN & $+$14 [9, 18] & $+$33 [28, 36] & $+$13 [10, 15] & $+$25 [20, 29] & $+$20 [17, 23]\\
Weighted pairs & 23.3 & 54.5 & 57.8 & 75.7 & 61.2\\
CRN, repeated & 8.5 & 25.0 & 39.9 & 55.7 & 41.1\\
Largest distance & 69.7 & 84.5 & 72.7 & 86.6 & 71.9\\
\addlinespace
\multicolumn{6}{@{}l}{\emph{Judged pairs per regression found}}\\
Independent sampling & 46.9 & 34.5 & 13.5 & 30.9 & 33.9\\
CRN & 46.9 & 34.5 & 13.5 & 31.0 & 33.5\\
LCM & 20.8 & 21.0 & 10.1 & 25.0 & 31.2\\
LCM $/$ CRN & .45 [.41, .50] & .61 [.56, .67] & .75 [.71, .79] & .81 [.77, .85] & .93 [.89, .99]\\
Weighted pairs & 26.2 & 25.1 & 9.5 & 25.9 & 29.0\\
CRN, repeated & 181.5 & 76.9 & 23.7 & 31.0 & 34.9\\
Largest distance & 10.4 & 15.9 & 10.9 & 23.2 & 34.3\\
\addlinespace
\multicolumn{6}{@{}l}{\emph{Regressions found, \%}}\\
Independent sampling & 29.3 & 35.1 & 27.6 & 38.7 & 31.2\\
CRN & 28.9 & 35.1 & 27.7 & 38.6 & 31.1\\
LCM & 16.0 & 24.9 & 20.8 & 34.5 & 26.7\\
Weighted pairs & 79.6 & 70.1 & 59.7 & 57.1 & 42.8\\
CRN, repeated & 99.7 & 94.0 & 93.0 & 38.6 & 48.8\\
Largest distance & 32.0 & 32.9 & 19.2 & 37.2 & 24.3\\
\bottomrule
\end{tabular*}
\end{table}

\paragraph{When the old choices already have labels.}
In the shopping task every product has a label of its own. If the labels of old choices are on file and only the average is wanted, they can be reweighted by the counts of the two versions (Appendix~\ref{app:pays}), and few new labels are needed. We charge half the cost of a judgment for each new label. At \$.37, with every pair charged in full for LCM, reweighting costs 35\% $[27,42]$ less than LCM after the change to FP8, 40\% $[33,45]$ less after that to INT4, 55\% $[50,60]$ less after the added prompt line, 47\% $[42,52]$ less with the larger model and 34\% $[29,38]$ less with the other product order. If LCM is charged for each product once, this advantage is 31 to 53\%. Without labels on file, the best estimate of this kind labels every product whose counts differ, and LCM costs 15 to 50\% less.

\paragraph{Summaries with human preferences.}
\Cref{tab:summarywins} compares the choices on the 600 posts. Common random numbers raise the agreement over independent sampling by at most 1.3 points, as little as in the shopping task and for the same reason: the model reasons for about 1{,}000 tokens before each choice.

Here the preference belongs to the pair, so the methods can estimate different net win rates. After the four updates with at least 95\% valid answers their estimates lie within .1 pp of each other. After the change to INT4, which lowers the net win rate by about 6 pp, LCM gives .2 pp less than the other two. Every 95\% interval of a difference between two methods contains zero.

\begin{table}[!htbp]
\centering
\caption{\textbf{In the summary task, too, the two versions agree about as often with common random numbers as with independent samples, and the methods estimate nearly the same net win rate.} \emph{Same choice} is the share of posts on which both versions choose the same summary, in \%. \emph{Net win rate} is the share of wins of the new version minus that of the old one, in pp, and the next column gives the difference between LCM and common random numbers with its 95\% interval. \emph{Valid} is the share of valid answers of the new version, in \%. 600 posts. $^{\dagger}$Fewer than 95\% valid answers.}\label{tab:summarywins}
\small\setlength{\tabcolsep}{3pt}\renewcommand{\arraystretch}{1.12}
\begin{tabular*}{\linewidth}{@{\extracolsep{\fill}}lrrrrrrrr@{}}
\toprule
 & \multicolumn{3}{c}{Same choice} & \multicolumn{4}{c}{Net win rate} & \\
\cmidrule(lr){2-4}\cmidrule(lr){5-8}
Update & Independent & CRN & LCM$(256)$ & Independent & CRN & LCM & LCM $-$ CRN & Valid\\
\midrule
FP8 & 74.3 & 74.7 & 94.4 & $+$.30 & $+$.31 & $+$.36 & $+$.05 [$-$.10, $+$.20] & 99.2\\
Added prompt line & 73.9 & 73.9 & 92.8 & $+$.44 & $+$.43 & $+$.50 & $+$.07 [$-$.12, $+$.27] & 99.0\\
INT4 (AWQ)$^{\dagger}$ & 68.4 & 68.6 & 86.0 & $-$5.86 & $-$5.87 & $-$6.06 & $-$.19 [$-$.46, $+$.08] & 93.5\\
Summary order & 67.5 & 68.8 & 80.7 & $+$.93 & $+$.98 & $+$.94 & $-$.04 [$-$.35, $+$.27] & 98.7\\
Larger model & 64.4 & 64.5 & 73.7 & $+$4.60 & $+$4.58 & $+$4.51 & $-$.07 [$-$.43, $+$.30] & 100.0\\
\bottomrule
\end{tabular*}
\end{table}

\Cref{tab:summarycount} gives the work and the cost of a test in which each method detects a change of 1 pp in its own net win rate. LCM costs 43 to 70\% less than common random numbers if every pair is paid in full, and 36 to 55\% less if \$.25 of the cost is for reading the post and is paid once. Even if \$.34 of it is for reading, LCM costs 30 to 45\% less. In rounds on a server the saving is 42 to 68\% and 35 to 52\%. One batch of all $h=512$ samples would undo it after the change to FP8, where LCM then costs 17\% more than common random numbers if pairs are paid in full and 80\% more if a post is read once.

\begin{table}[!htbp]
\centering
\caption{\textbf{LCM leaves fewer pairs to judge and costs less than common random numbers after every update in the summary task.} Pairs to judge and cost of LCM relative to common random numbers at their best number of repetitions, in \%, with 95\% intervals, when each method detects a change of 1 pp with a power of 80\%. \emph{In full}: \$.37 per pair. \emph{Post read once}: \$.25 per post and \$.12 per pair. $h$ is the budget of LCM, which uses each post once, and $m$ the number of repetitions of common random numbers; both belong to the first way of counting. 600 posts. $^{\dagger}$Fewer than 95\% valid answers.}\label{tab:summarycount}
\small\setlength{\tabcolsep}{2pt}\renewcommand{\arraystretch}{1.12}
\begin{tabular*}{\linewidth}{@{\extracolsep{\fill}}lrrrrrrr@{}}
\toprule
 & & & \multicolumn{3}{c}{Judged pairs} & \multicolumn{2}{c}{Cost, \%}\\
\cmidrule(lr){4-6}\cmidrule(l){7-8}
Update & $h$ & $m$ & LCM & CRN & \% & In full & Post read once\\
\midrule
FP8 & 512 & 256 & 194 & 763 & $-$74.6 [$-$76.8, $-$72.2] & $-$70.0 [$-$72.4, $-$67.1] & $-$53.5 [$-$57.4, $-$49.2]\\
Added prompt line & 256 & 128 & 369 & 1,358 & $-$72.8 [$-$75.3, $-$70.0] & $-$70.2 [$-$72.9, $-$67.2] & $-$55.1 [$-$59.0, $-$50.5]\\
INT4 (AWQ)$^{\dagger}$ & 128 & 32 & 963 & 3,196 & $-$69.9 [$-$72.2, $-$67.3] & $-$66.0 [$-$68.4, $-$63.2] & $-$52.0 [$-$55.7, $-$47.7]\\
Summary order & 128 & 4 & 2,728 & 6,521 & $-$58.2 [$-$61.1, $-$55.2] & $-$55.9 [$-$58.9, $-$52.7] & $-$45.9 [$-$49.3, $-$42.2]\\
Larger model & 64 & 2 & 5,290 & 9,533 & $-$44.5 [$-$47.6, $-$41.5] & $-$43.2 [$-$46.3, $-$40.1] & $-$36.4 [$-$39.4, $-$32.9]\\
\bottomrule
\end{tabular*}
\end{table}

At \$.37 per pair LCM also costs 6 to 17\% less than the weighted pairs of Appendix~\ref{app:pays}. If people have already compared an old choice with a fixed reference for every post, and only the average is wanted, these judgments can be reweighted as in the shopping task. This costs 17 to 53\% less than LCM after four of the five updates, and after the new order, where it costs 13\% less, the 95\% interval of the difference contains zero. If the judgments with the reference are made anew, LCM costs 48 to 67\% less.

\paragraph{A language model as the judge.}
Qwen3-32B judged one random pair for each of the 300 tuning posts, in both orders. The two judgments take .14\,s of GPU time, or \$.0002, as long as 2.6 samples from the old version. At this evaluation cost LCM with its best budget costs 1.1 to 1.7 times as much as common random numbers on the 600 posts. The model chose the same summary as the person in 66.7\% of the pairs $[61.8,71.3]$, where a pair counts half if the two orders disagree, as in 60 of the 300. We use the cost of the model and none of its preferences.

\subsection{Timed workloads: all methods}\label{app:timed}
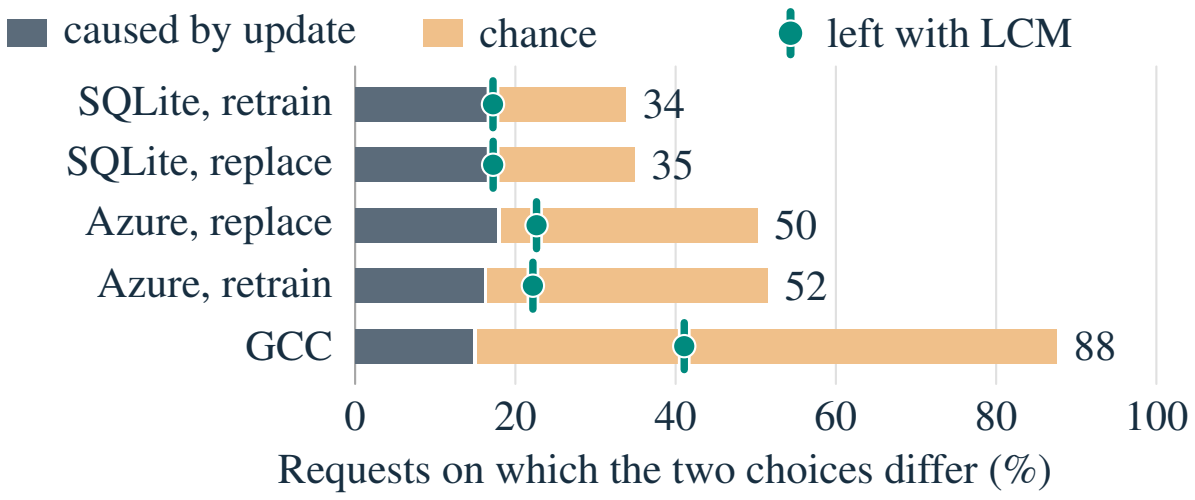
\begin{figure}[!htbp]
\centering
\input{figures/chance_timed.tex}
\caption{\textbf{At least half of the differences under independent sampling are chance differences, and LCM avoids most of these.} Share of requests on which the old and the new version choose differently in the timed workloads. The dark part of a bar is the distance between the two policies, which no method that follows $Q$ can avoid. LCM uses $h=16$ on GCC, 108 on SQLite and 32 on Azure. The values for SQLite come from the replay.}\label{fig:chancetimed}
\end{figure}

\paragraph{Time per request.}
\Cref{fig:chancetimed} shows how often the two versions choose differently. The distance between the two policies is 14.7\% on GCC, 16.6 and 16.5\% on SQLite, and 16.0 and 17.6\% on Azure, after retraining and replacement. The rest are chance differences, and LCM removes nearly all of them on SQLite and most of them on Azure and GCC.

\Cref{tab:timed} gives the live tests. The best budget depends on the cost of an evaluation. On GCC the saving grows from 10\% with $h=2$ to 72\% with $h=64$. On Azure, where an evaluation costs 227 samples after retraining and 418 after replacement, it peaks at $h=32$ and is 35 and 47\% at $h=64$. When requests run in batches on eight CPUs, the wall-clock time falls less than the time per request (column \emph{Per batch}).

If each request also includes the sampling and the evaluation of $X$, LCM saves 24.9\% $[24.5,25.3]$ on GCC. In the live test on SQLite it saves 13.9\% $[11.1,16.8]$ after retraining and 16.1\% $[13.3,18.7]$ after replacement. On Azure, with the mean time of two later evaluations of the same outcome for that of $X$, it saves 14.1\% $[10.3,17.4]$ and 16.8\% $[12.7,20.4]$.

\input{tables/timed.tex}

\paragraph{Comparison with the plug-in coupling.}
At the same expected sample size LCM saves more time than the plug-in coupling in every test (Tables~\ref{tab:timed}, \ref{tab:sqlreplay} and~\ref{tab:timedsmall}), and the interval of the difference includes zero after replacement on Azure and after both updates in the live test on SQLite. On GCC the difference is 2.5 to 6.5 pp for each budget from $h=2$ to 64, and 2.1 pp at $h=16$ on the 23 shapes at the usual input size, where its interval includes zero.

The plug-in coupling needs the right budget. In the live test on SQLite, 64 samples per version save about as much time as LCM$(32)$ and more than LCM with $h\le8$, whereas 1,024 make it 29\% slower than independent sampling after retraining. The replay tunes both methods on separate data (\cref{tab:sqlreplay}). LCM$(32)$ saves 6.98 and 7.24 pp more than the plug-in coupling at equal size, and the tuned LCM 2.77 and 2.34 pp more than the tuned plug-in coupling. Tuned full-batch matching is exact as well but saves less than the tuned plug-in coupling, so the advantage of LCM comes from stopping early. Compared with live timing on the tuning data, the replay understates the saving of the tuned plug-in coupling by 1.1 to 1.3 pp and that of LCM$(32)$ by .1 to .3 pp, which would leave LCM$(108)$ a lead of 1 to 2 pp.

\begin{table}[!htbp]
\centering
\caption{\textbf{In the replay on SQLite, a tuned LCM saves more than the tuned plug-in coupling, and LCM$(32)$ about as much as that method.} \emph{Agree} is the share of requests with $Y=X$ (\%), \emph{Samples} the mean number of samples without $X$, with \emph{equal size} matched to LCM$(32)$, and \emph{Saved} the time saved over independent sampling in \%. The lower half gives paired differences in time saved, in pp. All intervals are 95\%. 60 trainings and 320 queries, replayed with stored times.}\label{tab:sqlreplay}
\small\setlength{\tabcolsep}{3pt}\renewcommand{\arraystretch}{1.12}
\begin{tabular*}{\linewidth}{@{\extracolsep{\fill}}lrrrrrr@{}}
\toprule
 & \multicolumn{3}{c}{Retraining} & \multicolumn{3}{c}{Replacement}\\
\cmidrule(lr){2-4}\cmidrule(l){5-7}
Method & Agree & Samples & Saved & Agree & Samples & Saved\\
\midrule
Independent & 66.2 & 1.0 & --- & 65.1 & 1.0 & ---\\
LCM$(108)$, tuned & 82.8 & 41.0 & 46.8 [43.4, 50.2] & 82.8 & 41.3 & 48.8 [45.4, 52.1]\\
LCM$(32)$ & 81.6 & 14.2 & 44.7 [41.7, 47.6] & 81.4 & 14.4 & 46.0 [43.0, 48.9]\\
Full-batch(47), tuned & 82.1 & 93.0 & 42.0 [38.9, 45.1] & 82.0 & 93.0 & 44.6 [41.6, 47.6]\\
Plug-in(38), tuned & 82.5 & 76.0 & 44.1 [40.9, 47.2] & 82.4 & 76.0 & 46.4 [43.3, 49.5]\\
Plug-in, equal size & 79.2 & 14.2 & 37.7 [35.4, 39.9] & 78.9 & 14.4 & 38.8 [36.5, 41.0]\\
\midrule
\emph{Difference}\\
LCM$(108)$ $-$ plug-in(38) & & & $+2.77$ [2.30, 3.28] & & & $+2.34$ [1.88, 2.82]\\
LCM$(108)$ $-$ LCM$(32)$ & & & $+2.19$ [1.70, 2.70] & & & $+2.76$ [2.29, 3.24]\\
LCM$(108)$ $-$ full-batch(47) & & & $+4.83$ [4.24, 5.46] & & & $+4.14$ [3.62, 4.68]\\
LCM$(32)$ $-$ plug-in(38) & & & $+.58$ [.12, 1.06] & & & $-.42$ [$-$.81, $-$.01]\\
LCM$(32)$ $-$ plug-in, equal size & & & $+6.98$ [6.19, 7.78] & & & $+7.24$ [6.45, 8.05]\\
Full-batch(47) $-$ plug-in(38) & & & $-2.06$ [$-$2.32, $-$1.78] & & & $-1.80$ [$-$2.06, $-$1.53]\\
\bottomrule
\end{tabular*}
\end{table}

\begin{table}[!htbp]
\centering
\caption{\textbf{After a small update LCM saves more than the plug-in coupling, and common random numbers save more than LCM.} Azure with 10\% more training data, 64 configurations and 30 test trainings. \emph{Agree} is the share of requests with $Y=X$ (\%), \emph{New samples} the mean number of samples without $X$, with \emph{equal size} matched to LCM$(32)$ as closely as whole samples allow, and \emph{Time saved} is in \% of independent sampling in the same run. Bias is the TV distance of the output from $Q$, in pp. The lower half gives paired differences in time saved, in pp. All intervals are 95\%.}\label{tab:timedsmall}
\small\renewcommand{\arraystretch}{1.12}
\begin{tabular*}{\linewidth}{@{\extracolsep{\fill}}lrrrr@{}}
\toprule
Method & Agree & New samples & Time saved & Bias\\
\midrule
\emph{LCM and the plug-in coupling}\\
LCM$(16)$, tuned & 76.3 & 10.6 & 47.9 [40.4, 53.9] & 0\\
LCM$(32)$ & 81.1 & 17.0 & 47.3 [38.9, 54.1] & 0\\
Plug-in, 8 samples per version, tuned & 73.9 & 16.0 & 35.4 [27.0, 42.1] & .99\\
Plug-in, equal size & 75.1 & 17.3 & 35.8 [27.6, 42.4] & 1.08\\
Plug-in, 32 samples per version & --- & 64.0 & .1 [$-$19.3, 13.8] & ---\\
Plug-in, 64 samples per version & --- & 128.0 & $-$60.5 & ---\\
\addlinespace
\emph{CRN, timed next to LCM$(16)$}\\
LCM$(16)$ & 76.3 & 10.6 & 48.7 [41.2, 54.7] & 0\\
CRN & 81.1 & 1.0 & 62.5 [57.6, 67.0] & 0\\
\midrule
\emph{Difference} & & & &\\
LCM$(16)$ $-$ plug-in, 8 samples & & & $+12.5$ [7.5, 17.7] &\\
LCM$(32)$ $-$ plug-in, equal size & & & $+11.5$ [5.9, 17.3] &\\
LCM$(32)$ $-$ plug-in, 8 samples & & & $+12.0$ [6.0, 17.9] &\\
CRN $-$ LCM$(16)$ & & & $+13.8$ [7.4, 21.4] &\\
\bottomrule
\end{tabular*}
\end{table}

Stopping early gains little when all queries of a suite share one set of sampled models. We test this on PostgreSQL (Appendix~\ref{app:timedsetup}). On held-out queries the policy is not faster than the default plans: it saves $-5.6\%$ $[-19.9,7.1]$ of their time on CEB, $-5.1\%$ $[-7.4,-3.2]$ on Stack and $-1.9\%$ $[-11.1,3.8]$ on DSB.

With one set of models per suite, LCM saves 68\% of the time of independent sampling on CEB, 69\% on Stack and 71\% on DSB. The tuned plug-in coupling saves 2.3 pp $[1.6,3.0]$ more on CEB and 2.8 pp $[2.0,3.7]$ more on DSB, and the difference of .7 pp $[-.3,1.7]$ on Stack is not resolved. When queries arrive one at a time, LCM saves 67, 63 and 70\%, and the tuned plug-in coupling 7.2 pp $[4.9,10.8]$, 21.6 pp $[14.3,37.0]$ and 4.4 pp $[3.3,6.2]$ less. These savings include the time to train the sampled models.

\paragraph{The effect of bias.}
Sampling until a match, the biased alternative of the introduction, samples from the new version up to $k$ times, returns $X$ if it appears, and otherwise keeps the first sample. Table~\ref{tab:shortcut} gives the change that it reports in the objective of each policy: the code size on GCC, the virtual machine steps on SQLite, and on Azure the shortfall in throughput from the best configuration of each window. Lower is better for all three. With four samples the mean objective is lower than under either version in every row. Sampling until a match favors choices that both versions make often, and those that are rare under both become rarer still. On GCC and Azure this leaves fewer bad choices. After retraining on Azure, for example, a choice at least 10 pp below the best configuration has probability 7.7\% under the old version, 8.3\% under the new one and 6.4\% under sampling until a match. With more samples the output moves toward $P$ and the reported gain shrinks.

Over single trainings there are 191 pairs of an old and a new version, and sampling until a match reports a gain in 189 of them with 4 or 16 samples and in all 191 with 64. We call a version measurably worse or better if the true change is at least three standard errors and .1\% of the old mean, which holds in 181 pairs. The new version is worse in 45 of these, and sampling until a match reports that it is better in 43 with 4 or 16 samples and in all 45 with 64. The plug-in coupling gives the wrong sign in none of the 181 pairs at the expected sample size of LCM with $h=16$ on GCC and 32 elsewhere, and in none of those for which its budget was tuned. On Azure at that of LCM$(64)$ it does so in one of 46, where the true change is .046 pp.

\begin{table}[!htbp]
\centering
\caption{\textbf{Sampling until a match reports gains that the new version does not have.} \emph{True change} is the mean objective under $Q$ minus that under $P$, and the next two columns give the change that sampling until a match reports with up to $k$ samples, in bytes on GCC, steps on SQLite and pp on Azure. Lower is better. Brackets are paired 95\% intervals, which were computed for the true change and, except in the replay, for $k=4$. \emph{Missed} counts the trainings that it calls better, among those in which the new version is worse by at least three standard errors and .1\% of the old mean. It is the same for both columns.}\label{tab:shortcut}
\footnotesize\setlength{\tabcolsep}{2pt}\renewcommand{\arraystretch}{1.12}
\begin{tabular*}{\linewidth}{@{\extracolsep{\fill}}lrrrr@{}}
\toprule
Workload & True change & Reported, $k=4$ & Reported, $k=16$ & Missed\\
\midrule
GCC & $-21.2$ [$-$21.3, $-$21.0] & $-24.6$ [$-$24.8, $-$24.4] & $-20.1$ & ---\\
SQLite, replay: retraining & $-14{,}533$ [$-$19,306, $-$10,373] & $-17{,}320$ & $-11{,}601$ & 6 of 7\\
SQLite, replay: replacement & $-13{,}527$ [$-$18,309, $-$9,302] & $-17{,}044$ & $-11{,}423$ & 7 of 8\\
SQLite, live: retraining & $-11{,}352$ [$-$24,352, $-$2,630] & $-11{,}895$ [$-$21,650, $-$5,077] & $-7{,}247$ & 1 of 1\\
SQLite, live: replacement & $-9{,}928$ [$-$23,778, $-$869] & $-11{,}533$ [$-$22,051, $-$4,512] & $-6{,}874$ & 2 of 2\\
Azure, retraining & $+.090$ [$-$.166, .376] & $-.536$ [$-$.760, $-$.311] & $-.368$ & 6 of 6\\
Azure, replacement & $-.528$ [$-$.841, $-$.217] & $-.800$ [$-$1.101, $-$.510] & $-.702$ & ---\\
Azure, small update & $+.088$ [$-$.022, .214] & $-.569$ [$-$.782, $-$.374] & $-.351$ & 21 of 21\\
\bottomrule
\end{tabular*}
\end{table}

The plug-in coupling is biased far less (\cref{tab:timedbias}). Where the new policy is measurably better, the bias hides .2 to 4.3\% of its gain, with intervals that end between 6 and 13\% in the live test on SQLite, and about 4\% for the tuned plug-in coupling in the replay. At the expected sample size of LCM$(64)$ the share is 10.6\% on GCC. The bias changes which policy is better in two of 80 single trainings, and after the small update in three of 30 with the tuned budget and in two of 30 at equal size, all of them close to a tie. The distributions are exact on GCC and otherwise estimated from at least 12,288 stored samples for each training and input.

\begin{table}[!htbp]
\centering
\caption{\textbf{The bias of the plug-in coupling is small and changes no overall comparison of the two policies.} \emph{Change} is the mean objective under $Q$ minus that under $P$, and \emph{Bias} the mean under the plug-in coupling minus that under $Q$, both with 95\% intervals, in bytes on GCC, steps on SQLite and pp on Azure. Lower is better. \emph{Hidden} is the part of the gain that the bias hides, in \%, with a 95\% interval. It is given where the interval of the change excludes zero. \emph{Flips} counts the trainings in which the better policy differs. The tuned budget after the small update is 8 samples per version. SQLite is the live test.}\label{tab:timedbias}
\small\setlength{\tabcolsep}{4pt}\renewcommand{\arraystretch}{1.12}
\begin{tabular*}{\linewidth}{@{\extracolsep{\fill}}llrrrr@{}}
\toprule
Workload & Plug-in & Change & Bias & Hidden & Flips\\
\midrule
GCC & Equal size & $-21.2$ [$-$21.3, $-$21.0] & $+.036$ [.030, .041] & .2 [.1, .2] & 0 of 1\\
\addlinespace
SQLite, retraining & Equal size & $-11{,}352$ [$-$24,352, $-$2,630] & $+470$ [5, 1,056] & 4.1 [.5, 6.4] & 1 of 10\\
 & 64 samples & & $+366$ [148, 610] & 3.2 [1.6, 7.9] & 0 of 10\\
\addlinespace
SQLite, replacement & Equal size & $-9{,}928$ [$-$23,778, $-$869] & $+423$ [$-$45, 996] & 4.3 [$-$.7, 9.2] & 0 of 10\\
 & 64 samples & & $+333$ [130, 564] & 3.4 [1.3, 12.7] & 0 of 10\\
\addlinespace
Azure, retraining & Equal size & $+.090$ [$-$.166, .376] & $+.012$ [$-$.005, .030] & --- & 0 of 10\\
 & 64 samples & & $+.030$ [.015, .046] & --- & 1 of 10\\
\addlinespace
Azure, replacement & Equal size & $-.528$ [$-$.841, $-$.217] & $+.015$ [.003, .028] & 2.8 [.7, 6.5] & 0 of 10\\
 & 64 samples & & $+.019$ [.011, .028] & 3.6 [2.2, 7.5] & 0 of 10\\
\midrule
Azure, small update & 8 samples & $+.088$ [$-$.022, .214] & $-.008$ [$-$.018, .002] & --- & 3 of 30\\
 & Equal size & & $+.002$ [$-$.009, .013] & --- & 2 of 30\\
\bottomrule
\end{tabular*}
\end{table}

\subsection{When LCM lowers the cost}\label{app:pays}
\paragraph{Evaluation cost.}
Condition \eqref{eq:pays} follows from \cref{lem:survival}, because LCM$(h)$ with $h\ge2$ reads a second pair whenever the first misses. It is necessary but not sufficient.

In units of samples, a request costs $1+r(1-a)$ with independent sampling, and with LCM$(h)$ its mean number of new samples plus $r\mu_h$. In the five timed runs of \cref{tab:formula} this formula is .3 to 6.5 pp too low, because the evaluations that LCM still needs cost less on average than those of independent sampling.

When an evaluation costs few samples, LCM is slower than independent sampling, as in the last four rows of the table (Appendix~\ref{app:timedsetup}). If the answers are generated in batches of 16 and every batch is charged in full, the best budget is $h=16$, which takes 3.1 $[2.1,7.3]$ and 3.2 $[2.2,8.0]$ times as long as independent sampling. If a batch is cut to the budget, the smallest one that we tried, LCM$(4)$, is the best and takes 33\% $[12,119]$ and 35\% $[15,130]$ longer. By \eqref{eq:pays} no budget can save time here on average, because that needs evaluation costs above 21.7 and 13.9 samples.

\begin{table}[!htbp]
\centering
\caption{\textbf{Given the cost of an evaluation and the agreement rates, a simple cost formula gives the sign of the saving and its rough size.} Time saved over independent sampling in \%. \emph{Cost} is that of an evaluation, in samples. In the last four rows the reported saving is itself computed from stored samples and measured times. LCM$(16)$ is charged full batches there, and LCM$(4)$ batches cut to four samples.}\label{tab:formula}
\small\renewcommand{\arraystretch}{1.12}
\begin{tabular*}{\linewidth}{@{\extracolsep{\fill}}lrrr@{}}
\toprule
Run & Cost & Formula & Reported\\
\midrule
GCC, LCM$(16)$ & 15,389 & 52.9 & 53.2\\
SQLite live, retraining, LCM$(32)$ & 5,403 & 54.8 & 56.0\\
SQLite live, replacement, LCM$(32)$ & 7,687 & 58.2 & 61.5\\
Azure, retraining, LCM$(32)$ & 227 & 41.4 & 44.2\\
Azure, replacement, LCM$(32)$ & 418 & 46.3 & 52.8\\
\midrule
Cheap evaluations, new prompt, LCM$(16)$ & 14.7 & $-$202.0 & $-$208.5\\
Cheap evaluations, new model, LCM$(16)$ & 13.8 & $-$224.2 & $-$219.3\\
Cheap evaluations, new prompt, LCM$(4)$ & 14.7 & $-$35.7 & $-$32.9\\
Cheap evaluations, new model, LCM$(4)$ & 13.8 & $-$37.3 & $-$35.0\\
\bottomrule
\end{tabular*}
\end{table}

\paragraph{Inputs that return.}
Table~\ref{tab:timedcache} gives both methods a cache of every evaluation made so far. In the first column an input counts only at its first request within a pass or training, and the cache is emptied in between. In the second column results are kept throughout. On Azure independent sampling then finds a stored result for 96 and 97\% of its requests. The evaluations that remain cost about 9 and 14 samples per request, less than the 18 extra samples that LCM$(32)$ needs, and LCM is slower.

\input{tables/timed_cache.tex}

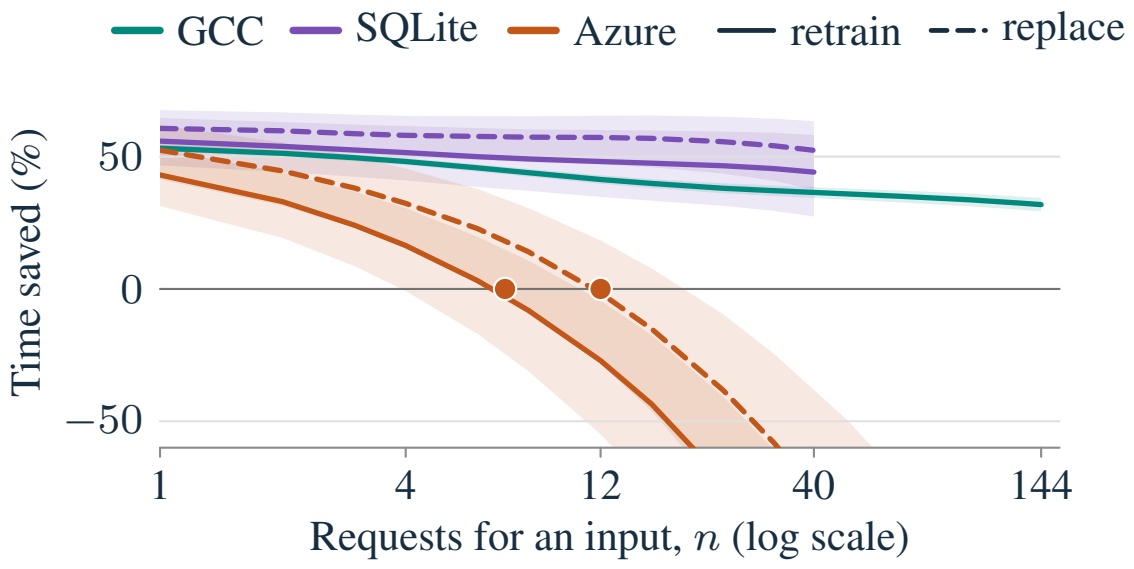
\begin{figure}[!htbp]
\centering
\input{figures/cache.tex}
\caption{\textbf{When inputs return, LCM keeps its lead where evaluations are expensive and loses it where they are cheap.} Time saved by LCM over the first $n$ requests for an input when both methods cache every past result, with $n$ on a logarithmic axis. Bands are 95\% intervals, and circles mark where independent sampling catches up. The curves for SQLite come from the live test with ten trainings. The curves of Azure are cut off at $-60$\% and end at $-162$\% and $-114$\%.}
\label{fig:even}
\end{figure}

The curves of \cref{fig:even} are averages over 1,000 random orders of the requests for each input. An input has 144 requests on GCC (one per pass), 40 on SQLite (ten trainings with four repetitions) and 60 on Azure (ten with six). On Azure independent sampling catches up at request 7 $[4,11]$ after retraining and at request 12 $[7,20]$ after replacement. If $X$ is also charged unless its result is stored, it catches up on GCC as well, and LCM is 1.4\% slower $[.3,2.5]$ after 144 requests.

\paragraph{Common random numbers.}
\Cref{tab:seedpaired} compares common random numbers with LCM after the two larger updates on SQLite and Azure. The random numbers of $X$ were not kept in these runs, so the method draws new ones until $P$ returns $X$ and then runs $Q$ once on them (\emph{Searched}). \emph{Stored} leaves out the time of this search. After replacement the two policies use different kinds of random numbers, and common random numbers save nothing. On GCC we computed only the agreement with common random numbers, which is 70.7\%, compared with 58.9\% for LCM$(16)$ (\cref{tab:timed}).

After the small update on Azure we replay the random weights that produced $X$ for the 160 rows of a trace and hardware profile that both policies use, and draw new weights for the 16 added rows. This method saves 13.8 pp more than LCM$(16)$ $[7.4,21.4]$ (\cref{tab:timedsmall}).

\Cref{tab:seeded} compares LCM with common random numbers with each of its two parts on 30 further trainings per workload. After the small update its lead over common random numbers is 2.5 to 2.9 pp in four timings of the same samples, and one of the four intervals includes zero. The table gives the first timing. On SQLite the combination is level with LCM$(32)$ on independent samples. LCM on independent samples saves 13.1 pp more than common random numbers on SQLite $[8.1,18.4]$ and 16.7 pp less after the small update $[10.0,25.1]$, and after retraining on Azure the difference is not resolved ($-4.4$ pp $[-17.3,5.1]$). On Azure LCM saves less than with the trainings of \cref{tab:timed,tab:timedsmall}, 33.3\% instead of 44.2\% after retraining and 41.9\% instead of 47.9\% after the small update.

\begin{table}[!htbp]
\centering
\caption{\textbf{On SQLite and Azure LCM saves more than common random numbers after three of the four larger updates, and after retraining on Azure the difference is not resolved.} Time saved over independent sampling in \%, and the saving of LCM$(32)$ minus that of common random numbers in pp, with paired 95\% intervals. \emph{Searched} is the method as timed, including the search for the random numbers of $X$. \emph{Stored} is recomputed from the same times without the samples from $P$. SQLite is the live test.}\label{tab:seedpaired}
\small\setlength{\tabcolsep}{4pt}\renewcommand{\arraystretch}{1.12}
\begin{tabular*}{\linewidth}{@{\extracolsep{\fill}}lrrrrr@{}}
\toprule
 & & \multicolumn{2}{c}{CRN} & \multicolumn{2}{c}{LCM$(32)$ $-$ CRN}\\
\cmidrule(lr){3-4}\cmidrule(l){5-6}
Workload & LCM$(32)$ & Searched & Stored & Searched & Stored\\
\midrule
SQLite, retraining & 56.0 & 38.1 & 38.3 & $+17.9$ [7.1, 29.4] & $+17.7$ [6.9, 29.1]\\
SQLite, replacement & 61.5 & $-$.7 & $-$.4 & $+62.2$ [49.9, 75.6] & $+62.0$ [49.7, 75.4]\\
Azure, retraining & 44.2 & 31.9 & 38.8 & $+12.3$ [2.9, 21.1] & $+5.5$ [$-$5.2, 14.8]\\
Azure, replacement & 52.8 & $-$9.4 & $-$2.6 & $+62.2$ [50.5, 74.5] & $+55.4$ [43.2, 67.8]\\
\bottomrule
\end{tabular*}
\end{table}

\begin{table}[!htbp]
\centering
\caption{\textbf{LCM with common random numbers saves more than either of its parts alone, except on SQLite, where it is level with LCM.} Replay with 30 test trainings per workload. \emph{Agree} is the share of requests with $Y=X$ (\%), \emph{New samples} the mean number of samples without $X$, and \emph{Time saved} is in \% of independent sampling. \emph{Lead} is the time saved by the combination minus that of the method in the row, in pp, with paired 95\% intervals.}\label{tab:seeded}
\footnotesize\setlength{\tabcolsep}{3pt}\renewcommand{\arraystretch}{1.12}
\begin{tabular*}{\linewidth}{@{\extracolsep{\fill}}llrrrr@{}}
\toprule
Workload & Method & Agree & New samples & Time saved & Lead\\
\midrule
Azure, small update & CRN & 82.2 & 1.0 & 58.7 & $+2.71$ [.35, 4.95]\\
 & LCM$(16)$ & 77.5 & 10.3 & 41.9 & $+19.45$ [13.76, 26.47]\\
 & LCM$(8)$, CRN & 84.8 & 3.3 & 61.4 &\\
\addlinespace
Azure, retraining & CRN & 68.6 & 1.0 & 37.7 & $+9.69$ [4.27, 14.13]\\
 & LCM$(32)$ & 78.2 & 18.7 & 33.3 & $+14.14$ [6.73, 23.16]\\
 & LCM$(16)$, CRN & 78.5 & 8.5 & 47.4 &\\
\addlinespace
SQLite, retraining & CRN & 75.7 & 1.0 & 33.2 & $+13.82$ [10.61, 17.47]\\
 & LCM$(32)$ & 80.9 & 14.8 & 46.3 & $+.71$ [$-$3.78, 4.90]\\
 & LCM$(32)$, CRN & 81.2 & 13.4 & 47.0 &\\
\bottomrule
\end{tabular*}
\end{table}

\paragraph{Importance weighting.}
Two estimates of the average change need samples but no probabilities and no matched pair. Both are unbiased and take $h$ samples per version for each request. The first runs every choice whose two counts differ and weights its result by the difference. The second starts from the stored result $f(X)$. With counts $N$ and $M$ of the $h$ old and the $h$ new samples and a baseline $b$, it is
\[
 (f(X)-b)\Big(\frac{M_X}{N_X}-1\Big)+B\,(f(V)-b),
\]
where $B=1$ with the probability that a new sample has an outcome with $N=0$, and $V$ is then such an outcome, drawn in proportion to $M$ and run. This is unbiased for every $b$ that does not use $f(X)$, and precise if $b$ is close to the result. We predict this baseline from the training data, or set it to zero on Azure, where that is faster.

\Cref{tab:weighting} gives the time of LCM divided by that of the faster estimate, for a test with a power of 80\% and at least 30 requests. The test looks for the true change, and on Azure after retraining, where this is not resolved, for .5 pp. LCM uses $h=16$ on GCC and after the small update on Azure, 108 in the replay on SQLite and 32 elsewhere, and importance weighting the fastest of its settings. LCM is faster on SQLite, with one interval that ends at 1.02. Weighting is faster on GCC and after the small update on Azure, and after the two larger updates on Azure no difference is resolved. Weighting removes the noise of the choices within a request, so it gains most when an update shifts all requests by similar amounts. A larger budget saves more time on GCC: with $h=256$, the best of 64, 108, 128 and 256, it takes .40 times as long as weighting if both versions run and 7.0 times with stored results. Common random numbers take 1.07 and 1.04 times as long there as LCM$(256)$.

\begin{table}[!htbp]
\centering
\caption{\textbf{Where only the average is wanted, LCM is faster than importance weighting on SQLite and, with $h=16$, slower on GCC and after the small update on Azure.} Time and new runs of LCM divided by those of the faster estimate (below 1, LCM needs less), as a geometric mean over trainings with 95\% intervals. GCC has one pair of policies, and its interval covers the shapes only. Computed from stored distributions and costs, without the time to predict the baseline.}\label{tab:weighting}
\footnotesize\setlength{\tabcolsep}{2pt}\renewcommand{\arraystretch}{1.12}
\begin{tabular*}{\linewidth}{@{\extracolsep{\fill}}lrrrr@{}}
\toprule
& \multicolumn{2}{c}{Both versions run} & \multicolumn{2}{c}{Old results stored}\\
\cmidrule(lr){2-3}\cmidrule(l){4-5}
Update & Time & New runs & Time & New runs\\
\midrule
SQLite, replay: retraining & .53 [.50, .58] & .51 [.48, .57] & .56 [.40, .99] & .92 [.39, 1.66]\\
SQLite, replay: replacement & .51 [.48, .56] & .50 [.47, .55] & .53 [.38, .92] & .72 [.37, 1.82]\\
SQLite, live: retraining & .71 [.57, .89] & .70 [.55, .88] & .53 [.46, .99] & 1.11 [.46, 2.58]\\
SQLite, live: replacement & .67 [.54, .88] & .66 [.51, .87] & .52 [.44, 1.02] & 1.52 [.44, 3.04]\\
GCC & 1.19 [1.16, 1.19] & 1.29 [1.26, 1.30] & 21.0 [20.1, 21.9] & 314 [309, 320]\\
Azure: retraining & 1.12 [.87, 1.34] & .87 [.69, 1.05] & .90 [.79, 1.18] & .77 [.52, .99]\\
Azure: replacement & 1.01 [.80, 1.14] & .82 [.63, .95] & 1.26 [.97, 1.64] & 1.14 [.91, 2.58]\\
Azure: small update & 1.31 [1.19, 1.49] & 1.05 [.89, 1.24] & 1.32 [1.12, 1.51] & 1.01 [.90, 1.16]\\
\bottomrule
\end{tabular*}
\end{table}

A regression suite passes over a fixed list of requests as often as needed. If both versions run, LCM then takes .47 to .99 times as long as weighting after seven of the eight updates of \cref{tab:weighting}, and 1.9 times as long $[1.7,2.2]$ after the small update. With stored results it takes .47 to .99 times as long on GCC and SQLite and 2.3 to 4.1 times as long on Azure.

\paragraph{Inverse-probability weighting of pairs.}
Some results exist only for a pair, as when a person says which of two choices is better. Let $v(x,y)$ be the result for the pair $(x,y)$, with $v(x,x)=0$. Draw $h$ samples from each version and match equal ones, and let $T$ be the share of unmatched samples. If $T>0$, draw $U$ from the unmatched samples of $P$ and $V$ from those of $Q$, independently and uniformly. Evaluate the pair with probability $\rho=\min(1,kT)$ and set
\begin{equation*}
Z=\frac{T}{\rho}\,v(U,V)\quad\text{if it is evaluated},\qquad Z=0\quad\text{otherwise}.
\end{equation*}
For $k=1$ the weight is one, and $Z$ is the result of full-batch matching, in which a pair differs with probability $T$. For every $k\ge1$ the conditional expectation given the two batches is $\rho\,(T/\rho)\,\E[v(U,V)]=T\,\E[v(U,V)]$. It does not depend on $k$, and if $v(x,y)=f(y)-f(x)$, this average is the change in the mean of $f$. A larger $k$ evaluates a larger share of the requests and needs fewer requests.

Sampling evaluations with such a probability and dividing by it follows \citet{angelopoulos2025cost} and \citet{schnabel2016unbiased}. \Cref{tab:pickscost} gives the cost of this estimate in the shopping task.

%% file: tables/rings.tex
\begin{tabular*}{\linewidth}{@{\extracolsep{\fill}}lrrrrr@{\hskip 16pt}rrrrr@{}}
\toprule
& \multicolumn{5}{c}{Merged failures} & \multicolumn{5}{c}{Split failures}\\
\cmidrule(lr){2-6}\cmidrule(l){7-11}
Method & Samples & Agree & Break-even & Plug-in & Bias & Samples & Agree & Break-even & Plug-in & Bias\\
\midrule
Independent & 2.0 & 42.3 & --- & --- & --- & 2.0 & 39.0 & --- & --- & ---\\
LCM$(2)$ & 3.2 & 46.4 & 28.3 & 42.7 & .09 & 3.2 & 42.0 & 41.4 & 39.5 & .11\\
LCM$(4)$ & 5.3 & 50.3 & 53 & 48.4 & 1.05 & 5.5 & 44.8 & 81 & 43.8 & .93\\
LCM$(8)$ & 9.1 & 53.6 & 118 & 52.4 & .87 & 9.8 & 47.1 & 188 & 46.6 & .81\\
LCM$(16)$ & 16.3 & 55.9 & 310 & 55.2 & 1.06 & 18.2 & 48.7 & 507 & 48.5 & .94\\
LCM$(32)$ & 30.2 & 57.4 & --- & --- & --- & 34.4 & 49.8 & --- & --- & ---\\
LCM$(64)$ & 57.1 & 58.3 & --- & --- & --- & 66.3 & 50.4 & --- & --- & ---\\
\midrule
Maximum $1-d$ & --- & 59.3 & --- & --- & --- & --- & 51.2 & --- & --- & ---\\
\bottomrule
\end{tabular*}

%% file: figures/chance_timed.tex
\begin{tikzpicture}[x=\figx,y=1cm,font=\footnotesize,line join=round,line cap=round]
\definecolor{ring}{HTML}{008A7E}\definecolor{ink}{HTML}{172E40}\definecolor{upd}{HTML}{5B6B7A}\definecolor{luck}{HTML}{F0C08A}\definecolor{rd}{HTML}{7A4FB5}\definecolor{bl}{HTML}{C2571A}
\draw[black!35,line width=.4pt] (0.000,0)--(0.000,2.100);\node[anchor=north,text=ink,inner sep=3pt] at (0.000,0) {0};
\draw[black!12,line width=.4pt] (1.060,0)--(1.060,2.100);\node[anchor=north,text=ink,inner sep=3pt] at (1.060,0) {20};
\draw[black!12,line width=.4pt] (2.120,0)--(2.120,2.100);\node[anchor=north,text=ink,inner sep=3pt] at (2.120,0) {40};
\draw[black!12,line width=.4pt] (3.180,0)--(3.180,2.100);\node[anchor=north,text=ink,inner sep=3pt] at (3.180,0) {60};
\draw[black!12,line width=.4pt] (4.240,0)--(4.240,2.100);\node[anchor=north,text=ink,inner sep=3pt] at (4.240,0) {80};
\draw[black!12,line width=.4pt] (5.300,0)--(5.300,2.100);\node[anchor=north,text=ink,inner sep=3pt] at (5.300,0) {100};
\node[anchor=east,text=ink,inner sep=4pt] at (0,1.850) {SQLite, retrain};
\fill[upd] (0,1.735) rectangle (0.880,1.965);\fill[luck] (0.910,1.735) rectangle (1.790,1.965);
\node[anchor=west,text=ink,inner sep=3pt] at (1.790,1.850) {34};
\draw[white,line width=2.4pt] (0.912,1.695)--(0.912,2.005);\draw[ring,line width=1.4pt] (0.912,1.695)--(0.912,2.005);\filldraw[draw=white,fill=ring,line width=.4pt] (0.912,1.850) circle (2.1pt);
\node[anchor=east,text=ink,inner sep=4pt] at (0,1.450) {SQLite, replace};
\fill[upd] (0,1.335) rectangle (0.874,1.565);\fill[luck] (0.904,1.335) rectangle (1.848,1.565);
\node[anchor=west,text=ink,inner sep=3pt] at (1.848,1.450) {35};
\draw[white,line width=2.4pt] (0.913,1.295)--(0.913,1.605);\draw[ring,line width=1.4pt] (0.913,1.295)--(0.913,1.605);\filldraw[draw=white,fill=ring,line width=.4pt] (0.913,1.450) circle (2.1pt);
\node[anchor=east,text=ink,inner sep=4pt] at (0,1.050) {Azure, replace};
\fill[upd] (0,0.935) rectangle (0.935,1.165);\fill[luck] (0.965,0.935) rectangle (2.661,1.165);
\node[anchor=west,text=ink,inner sep=3pt] at (2.661,1.050) {50};
\draw[white,line width=2.4pt] (1.200,0.895)--(1.200,1.205);\draw[ring,line width=1.4pt] (1.200,0.895)--(1.200,1.205);\filldraw[draw=white,fill=ring,line width=.4pt] (1.200,1.050) circle (2.1pt);
\node[anchor=east,text=ink,inner sep=4pt] at (0,0.650) {Azure, retrain};
\fill[upd] (0,0.535) rectangle (0.847,0.765);\fill[luck] (0.877,0.535) rectangle (2.731,0.765);
\node[anchor=west,text=ink,inner sep=3pt] at (2.731,0.650) {52};
\draw[white,line width=2.4pt] (1.176,0.495)--(1.176,0.805);\draw[ring,line width=1.4pt] (1.176,0.495)--(1.176,0.805);\filldraw[draw=white,fill=ring,line width=.4pt] (1.176,0.650) circle (2.1pt);
\node[anchor=east,text=ink,inner sep=4pt] at (0,0.250) {GCC};
\fill[upd] (0,0.135) rectangle (0.779,0.365);\fill[luck] (0.809,0.135) rectangle (4.642,0.365);
\node[anchor=west,text=ink,inner sep=3pt] at (4.642,0.250) {88};
\draw[white,line width=2.4pt] (2.177,0.095)--(2.177,0.405);\draw[ring,line width=1.4pt] (2.177,0.095)--(2.177,0.405);\filldraw[draw=white,fill=ring,line width=.4pt] (2.177,0.250) circle (2.1pt);
\node[anchor=north,text=ink] at (2.050,-.34) {Requests on which the two choices differ (\%)};
\fill[upd] (-2.300,2.230) rectangle (-2.040,2.410);\node[anchor=west,text=ink,inner sep=3pt] at (-2.040,2.320) {caused by update};
\fill[luck] (0.450,2.230) rectangle (0.710,2.410);\node[anchor=west,text=ink,inner sep=3pt] at (0.710,2.320) {chance};
\draw[ring,line width=1.5pt] (2.880,2.180)--(2.880,2.460);\filldraw[draw=white,fill=ring,line width=.4pt] (2.880,2.320) circle (2.4pt);\node[anchor=west,text=ink,inner sep=3pt] at (3.010,2.320) {left with LCM};
\end{tikzpicture}

%% file: tables/timed.tex
\begin{table}[!htbp]
\centering
\caption{\textbf{LCM saves 44 to 62\% of the time of independent sampling in the live tests, and more than the plug-in coupling at the same expected sample size.} \emph{Agree} is the share of requests with $Y=X$ (\%), and \emph{ms} the mean time per request. \emph{Time saved} and \emph{Per batch} are in \% of independent sampling, with 95\% intervals for the first. \emph{Bias} is the TV distance of the output from $Q$, in pp. \emph{LCM leads by} is the time saved by LCM minus that of the method in the row, in pp, with paired 95\% intervals. \emph{Equal size} matches the expected sample size of LCM.}\label{tab:timed}
\footnotesize\renewcommand{\arraystretch}{1.12}
\setlength{\tabcolsep}{2pt}
\begin{tabular*}{\linewidth}{@{\extracolsep{\fill}}lrrrrrr@{}}
\toprule
Method & Agree & ms & Time saved & Per batch & Bias & LCM leads by\\
\midrule
\multicolumn{7}{@{}l}{\emph{GCC}}\\
Independent & 12.4 & 77.30 & --- & --- & 0 & \\
LCM$(16)$ & 58.9 & 36.19 & 53.2 [52.5, 53.9] & 50.6 & 0 & \\
Plug-in, equal size & 56.6 & 38.15 & 50.6 [49.9, 51.4] & 48.3 & .57 & $+2.54$ [1.65, 3.41]\\
\addlinespace
\multicolumn{7}{@{}l}{\emph{SQLite live, retraining}}\\
Independent & 66.7 & 88.20 & --- & --- & 0 & \\
LCM$(32)$ & 85.2 & 38.79 & 56.0 [47.1, 64.7] & 42.1 & 0 & \\
Plug-in, equal size & 82.0 & 48.32 & 45.2 [35.5, 54.1] & 35.8 & .88 & $+10.80$ [$-$.81, 22.89]\\
Plug-in, 64 samples & 86.7 & 38.44 & 56.4 [46.7, 65.3] & 45.6 & .46 & $-.40$ [$-$7.27, 6.45]\\
\addlinespace
\multicolumn{7}{@{}l}{\emph{SQLite live, replacement}}\\
Independent & 66.1 & 94.36 & --- & --- & 0 & \\
LCM$(32)$ & 86.0 & 36.31 & 61.5 [54.9, 68.3] & 49.3 & 0 & \\
Plug-in, equal size & 82.9 & 44.46 & 52.9 [44.6, 61.3] & 43.3 & .88 & $+8.64$ [$-$.17, 17.58]\\
Plug-in, 64 samples & 86.5 & 38.87 & 58.8 [49.6, 67.0] & 44.5 & .48 & $+2.72$ [$-$4.15, 10.16]\\
\addlinespace
\multicolumn{7}{@{}l}{\emph{Azure, retraining}}\\
Independent & 48.5 & 3.49 & --- & --- & 0 & \\
LCM$(32)$ & 77.8 & 1.95 & 44.2 [32.7, 53.4] & 32.1 & 0 & \\
Plug-in, equal size & 72.7 & 2.38 & 31.8 [20.1, 41.6] & 24.9 & 1.14 & $+12.41$ [2.91, 22.17]\\
\addlinespace
\multicolumn{7}{@{}l}{\emph{Azure, replacement}}\\
Independent & 49.8 & 3.47 & --- & --- & 0 & \\
LCM$(32)$ & 77.4 & 1.64 & 52.8 [41.7, 62.0] & 38.3 & 0 & \\
Plug-in, equal size & 73.6 & 1.94 & 44.3 [33.5, 52.8] & 34.1 & 1.08 & $+8.53$ [$-$.84, 17.43]\\
\bottomrule
\end{tabular*}
\end{table}

%% file: tables/timed_cache.tex
\begin{table}[!htbp]
\centering
\caption{\textbf{A cache changes the result only when inputs return.} Time saved by LCM over independent sampling, in \%, with 95\% intervals, with $h=16$ on GCC and 32 elsewhere. \emph{First request}: only the first request for each input within a pass or training counts, so that every input is new. \emph{All repetitions}: both methods keep every result across repetitions, passes and trainings. The last column is LCM minus the plug-in coupling at equal size on first requests, in pp. SQLite is the live test.}\label{tab:timedcache}
\small\renewcommand{\arraystretch}{1.12}
\begin{tabular*}{\linewidth}{@{\extracolsep{\fill}}lrrr@{}}
\toprule
 & First request & All repetitions & LCM $-$ plug-in\\
\midrule
GCC & 53.2 [52.5, 53.9] & 31.3 & $+$2.54 [1.65, 3.41]\\
SQLite, retraining & 51.3 [33.0, 67.0] & 49.3 & $+$10.42 [$-$11.43, 34.20]\\
SQLite, replacement & 64.2 [50.8, 76.4] & 57.4 & $+$10.82 [$-$4.29, 28.21]\\
Azure, retraining & 33.5 [6.0, 53.0] & $-$171.7 [$-$219.4, $-$131.1] & $+$4.86 [$-$17.85, 25.43]\\
Azure, replacement & 49.7 [32.5, 64.0] & $-$107.5 [$-$156.0, $-$71.3] & $+$3.18 [$-$13.65, 20.97]\\
\bottomrule
\end{tabular*}
\end{table}

%% file: figures/cache.tex
\begin{tikzpicture}[x=\figx,y=1cm,font=\footnotesize,line join=round,line cap=round]
\definecolor{ring}{HTML}{008A7E}\definecolor{ink}{HTML}{172E40}\definecolor{sql}{HTML}{7A4FB5}\definecolor{az}{HTML}{C2571A}
\begin{scope}[shift={(0.000,0)}]
\begin{scope}\clip (0.000,0) rectangle (5.950,2.450);
\fill[ring,opacity=.13] (0.000,2.002)--(0.812,1.969)--(1.288,1.940)--(1.625,1.916)--(2.100,1.875)--(2.437,1.844)--(2.914,1.802)--(3.251,1.777)--(3.725,1.749)--(4.062,1.734)--(4.539,1.715)--(4.876,1.702)--(5.351,1.681)--(5.688,1.661)--(5.828,1.652)--(5.828,1.563)--(5.688,1.574)--(5.351,1.597)--(4.876,1.623)--(4.539,1.641)--(4.062,1.665)--(3.725,1.683)--(3.251,1.717)--(2.914,1.746)--(2.437,1.793)--(2.100,1.826)--(1.625,1.870)--(1.288,1.895)--(0.812,1.926)--(0.000,1.960)--cycle;
\fill[sql,opacity=.13] (0.000,2.180)--(0.812,2.154)--(1.288,2.137)--(1.625,2.128)--(2.100,2.114)--(2.437,2.106)--(2.914,2.102)--(3.251,2.098)--(3.725,2.091)--(4.062,2.083)--(4.325,2.068)--(4.325,1.529)--(4.062,1.566)--(3.725,1.600)--(3.251,1.634)--(2.914,1.659)--(2.437,1.699)--(2.100,1.724)--(1.625,1.768)--(1.288,1.792)--(0.812,1.824)--(0.000,1.867)--cycle;
\fill[sql,opacity=.13] (0.000,2.233)--(0.812,2.218)--(1.288,2.203)--(1.625,2.195)--(2.100,2.193)--(2.437,2.192)--(2.914,2.196)--(3.251,2.197)--(3.725,2.189)--(4.062,2.176)--(4.325,2.160)--(4.325,1.708)--(4.062,1.765)--(3.725,1.813)--(3.251,1.855)--(2.914,1.874)--(2.437,1.889)--(2.100,1.905)--(1.625,1.924)--(1.288,1.944)--(0.812,1.972)--(0.000,1.993)--cycle;
\fill[az,opacity=.13] (0.000,1.971)--(0.812,1.822)--(1.288,1.693)--(1.625,1.585)--(2.100,1.395)--(2.437,1.237)--(2.914,0.973)--(3.251,0.745)--(3.725,0.338)--(4.062,-0.016)--(4.539,-0.615)--(4.799,-0.984)--(4.799,-2.707)--(4.539,-2.219)--(4.062,-1.394)--(3.725,-0.887)--(3.251,-0.270)--(2.914,0.089)--(2.437,0.506)--(2.100,0.753)--(1.625,1.036)--(1.288,1.200)--(0.812,1.387)--(0.000,1.598)--cycle;
\fill[az,opacity=.13] (0.000,2.135)--(0.812,2.019)--(1.288,1.930)--(1.625,1.846)--(2.100,1.711)--(2.437,1.585)--(2.914,1.371)--(3.251,1.186)--(3.725,0.883)--(4.062,0.620)--(4.539,0.189)--(4.799,-0.090)--(4.799,-2.068)--(4.539,-1.562)--(4.062,-0.776)--(3.725,-0.304)--(3.251,0.242)--(2.914,0.555)--(2.437,0.910)--(2.100,1.107)--(1.625,1.323)--(1.288,1.455)--(0.812,1.600)--(0.000,1.774)--cycle;
\end{scope}
\draw[black!12,line width=.4pt] (0.000,0.175)--(5.950,0.175);
\node[anchor=east,text=ink,inner sep=3pt] at (0.000,0.175) {$-50$};
\draw[black!55,line width=.4pt] (0.000,1.050)--(5.950,1.050);
\node[anchor=east,text=ink,inner sep=3pt] at (0.000,1.050) {$0$};
\draw[black!12,line width=.4pt] (0.000,1.925)--(5.950,1.925);
\node[anchor=east,text=ink,inner sep=3pt] at (0.000,1.925) {$50$};
\draw[black!45,line width=.4pt] (0.000,0)--(0.000,-.06);\node[anchor=north,text=ink,inner sep=4pt] at (0.000,0) {1};
\draw[black!45,line width=.4pt] (1.625,0)--(1.625,-.06);\node[anchor=north,text=ink,inner sep=4pt] at (1.625,0) {4};
\draw[black!45,line width=.4pt] (2.914,0)--(2.914,-.06);\node[anchor=north,text=ink,inner sep=4pt] at (2.914,0) {12};
\draw[black!45,line width=.4pt] (4.325,0)--(4.325,-.06);\node[anchor=north,text=ink,inner sep=4pt] at (4.325,0) {40};
\draw[black!45,line width=.4pt] (5.828,0)--(5.828,-.06);\node[anchor=north,text=ink,inner sep=4pt] at (5.828,0) {144};
\draw[black!45,line width=.4pt] (0.000,0)--(5.950,0);
\begin{scope}\clip (0.000,0) rectangle (5.950,2.450);
\draw[ring,solid,line width=1pt] (0.000,1.981)--(0.812,1.947)--(1.288,1.918)--(1.625,1.893)--(2.100,1.851)--(2.437,1.819)--(2.914,1.774)--(3.251,1.748)--(3.725,1.716)--(4.062,1.700)--(4.539,1.679)--(4.876,1.664)--(5.351,1.640)--(5.688,1.618)--(5.828,1.608);
\draw[sql,solid,line width=1pt] (0.000,2.028)--(0.812,1.993)--(1.288,1.969)--(1.625,1.952)--(2.100,1.925)--(2.437,1.910)--(2.914,1.893)--(3.251,1.882)--(3.725,1.865)--(4.062,1.846)--(4.325,1.823);
\draw[sql,densely dashed,line width=1pt] (0.000,2.112)--(0.812,2.096)--(1.288,2.077)--(1.625,2.066)--(2.100,2.059)--(2.437,2.054)--(2.914,2.052)--(3.251,2.046)--(3.725,2.024)--(4.062,1.997)--(4.325,1.967);
\draw[az,solid,line width=1pt] (0.000,1.804)--(0.812,1.627)--(1.288,1.471)--(1.625,1.337)--(2.100,1.105)--(2.437,0.908)--(2.914,0.576)--(3.251,0.289)--(3.725,-0.216)--(4.062,-0.643)--(4.539,-1.350)--(4.799,-1.778);
\draw[az,densely dashed,line width=1pt] (0.000,1.968)--(0.812,1.830)--(1.288,1.717)--(1.625,1.616)--(2.100,1.449)--(2.437,1.296)--(2.914,1.023)--(3.251,0.786)--(3.725,0.380)--(4.062,0.031)--(4.539,-0.562)--(4.799,-0.950);
\end{scope}
\filldraw[draw=white,fill=az,line width=.4pt] (2.282,1.050) circle (2.1pt);
\filldraw[draw=white,fill=az,line width=.4pt] (2.914,1.050) circle (2.1pt);
\end{scope}
\node[anchor=north,text=ink] at (2.975,-.36) {Requests for an input, $n$ (log scale)};
\node[rotate=90,anchor=south,text=ink] at (-.62,1.225) {Time saved (\%)};
\draw[ring,line width=1.4pt] (-0.300,2.760)--+(.3,0);\node[anchor=west,text=ink,inner sep=3pt] at (0.000,2.760) {GCC};
\draw[sql,line width=1.4pt] (0.880,2.760)--+(.3,0);\node[anchor=west,text=ink,inner sep=3pt] at (1.180,2.760) {SQLite};
\draw[az,line width=1.4pt] (2.320,2.760)--+(.3,0);\node[anchor=west,text=ink,inner sep=3pt] at (2.620,2.760) {Azure};
\draw[ink,solid,line width=.9pt] (3.700,2.760)--+(.36,0);\node[anchor=west,text=ink,inner sep=3pt] at (4.060,2.760) {retrain};
\draw[ink,densely dashed,line width=.9pt] (5.100,2.760)--+(.36,0);\node[anchor=west,text=ink,inner sep=3pt] at (5.460,2.760) {replace};
\end{tikzpicture}